\documentclass[10pt,a4paper,twocolumn]{article}

\usepackage[T1]{fontenc}
\usepackage[utf8]{inputenc}
\usepackage[british]{babel}
\usepackage{amsmath}
\usepackage{amsthm}
\usepackage{newtxtext,newtxmath}
\usepackage{microtype}
\usepackage[a4paper,left=1.9cm,right=1.9cm,top=2cm,bottom=2.1cm,columnsep=0.75cm]{geometry}
\usepackage{graphicx}
\usepackage{booktabs}
\usepackage{tabularx}
\usepackage{array}
\usepackage{multirow}
\usepackage[table]{xcolor}
\usepackage{enumitem}
\usepackage{titlesec}
\usepackage[font=small,labelfont=bf,labelsep=colon,justification=justified,singlelinecheck=false,skip=5pt]{caption}
\usepackage{subcaption}
\usepackage{float}
\usepackage[round,authoryear]{natbib}
\usepackage{listings}
\usepackage{tikz}
\usepackage{pgfplots}
\usepackage{hyperref}

\pgfplotsset{compat=1.18}
\usetikzlibrary{arrows.meta,positioning,calc,fit,backgrounds,shapes.geometric,shapes.misc,decorations.pathreplacing}

\newcommand{\authorone}{Bruno Nad}
\newcommand{\authortwo}{Paulo Sankovic}
\newcommand{\authorthree}{Ivan Muzic}
\newcommand{\affiliation}{NewsLabs Research}
\newcommand{\paperdate}{December 2026}
\newcommand{\papertitle}{The NewsLabs Leaderboard: Evaluating Language Models on the Work of Journalists}

\newcommand{\nrequests}{25}      % requests in the writing test
\newcommand{\nlinkrequests}{20}  % requests whose guidelines ask for links
\newcommand{\nsetups}{ten}
\newcommand{\nmakers}{six}

\definecolor{linkblue}{HTML}{1F3F8F}
\definecolor{nlblue}{HTML}{1F4E8C}
\definecolor{nlteal}{HTML}{1F7A6D}
\definecolor{nlorange}{HTML}{C4661F}
\definecolor{nlpurple}{HTML}{6B4FA3}
\definecolor{nlred}{HTML}{A8324A}
\definecolor{nlgray}{HTML}{5F6B7A}
\definecolor{nlink}{HTML}{22252B}
\definecolor{nlrule}{HTML}{C9CED6}
\definecolor{nlfill}{HTML}{F4F6F9}
\definecolor{mkopenai}{HTML}{23284A}
\definecolor{mkanthropic}{HTML}{C8755A}
\definecolor{mkgoogle}{HTML}{2E9E5B}
\definecolor{mkdeepseek}{HTML}{3B7DE0}
\definecolor{mkxai}{HTML}{8A8D93}
\definecolor{mkmistral}{HTML}{E9A21C}

\hypersetup{
  colorlinks=true,linkcolor=linkblue,citecolor=linkblue,urlcolor=linkblue,
  pdftitle={\papertitle},
  pdfauthor={\authorone, \authortwo, \authorthree},
  pdfsubject={Evaluation of language models on newsroom work},
  pdfkeywords={evaluation, benchmark, journalism, large language models, attribution, instruction following, speech recognition}
}

\setlist{nosep,leftmargin=1.4em}
\titleformat{\section}{\fontsize{14}{16}\selectfont\bfseries}{\thesection}{0.8em}{}
\titleformat{\subsection}{\fontsize{11.5}{13.5}\selectfont\bfseries}{\thesubsection}{0.7em}{}
\titleformat{\subsubsection}{\fontsize{10}{12}\selectfont\bfseries}{\thesubsubsection}{0.6em}{}
\titlespacing*{\section}{0pt}{1.5em}{0.7em}
\titlespacing*{\subsection}{0pt}{1.15em}{0.5em}
\titlespacing*{\subsubsection}{0pt}{0.9em}{0.35em}

\newcommand{\head}[1]{\par\vspace{0.55em}\noindent\textbf{#1}\hspace{0.6em}}

\addto\extrasbritish{%
  }
\newcommand{\rref}[1]{\autoref{#1}}
\newcommand{\eref}[1]{Equation~\eqref{#1}}

\newcolumntype{R}{>{\raggedleft\arraybackslash}X}
\newcolumntype{L}{>{\raggedright\arraybackslash}X}
\newcolumntype{P}[1]{>{\raggedright\arraybackslash}p{#1}}

\newtheoremstyle{nlstyle}{0.7em}{0.7em}{\itshape}{}{\bfseries}{}{0.6em}{\thmname{#1} \thmnumber{#2}\thmnote{ (#3)}}
\theoremstyle{nlstyle}
\newtheorem{principle}{Principle}
\newtheorem{definition}{Definition}

\newcommand{\yes}{\textcolor{nlblue}{$\bullet$}}
\newcommand{\partly}{\textcolor{nlblue}{$\circ$}}

\newcommand{\byC}{\textsf{C}}
\newcommand{\byJ}{\textsf{J}}

\newcommand{\sh}[1]{%
  \ifnum#1>95 \cellcolor{white}#1\%\else
  \ifnum#1>85 \cellcolor{nlorange!10}#1\%\else
  \ifnum#1>70 \cellcolor{nlorange!24}#1\%\else
  \ifnum#1>55 \cellcolor{nlorange!40}#1\%\else
  \cellcolor{nlorange!58}#1\%\fi\fi\fi\fi}

\lstdefinestyle{nl}{
  basicstyle=\ttfamily\fontsize{7.2}{9}\selectfont,
  columns=fullflexible,keepspaces=true,
  backgroundcolor=\color{nlfill},
  frame=single,rulecolor=\color{nlrule},framerule=0.4pt,
  xleftmargin=4pt,xrightmargin=4pt,framesep=4pt,
  breaklines=true,showstringspaces=false,
  aboveskip=6pt,belowskip=4pt
}
\tikzset{
  box/.style={draw=nlink,line width=0.5pt,rounded corners=2pt,fill=white,align=center,inner sep=4pt,font=\footnotesize},
  soft/.style={draw=nlrule,line width=0.5pt,rounded corners=2pt,fill=nlfill,align=center,inner sep=4pt,font=\footnotesize},
  tiny/.style={font=\scriptsize,align=center},
  flow/.style={-{Stealth[length=4.5pt,width=3.6pt]},line width=0.5pt,draw=nlink},
  back/.style={-{Stealth[length=4.5pt,width=3.6pt]},line width=0.5pt,draw=nlred,dashed},
}

\begin{document}

\twocolumn[{%
  \begin{center}
    \vspace*{0.2em}
    {\fontsize{17}{21}\selectfont\bfseries The NewsLabs Leaderboard:\\[0.15em]
    Evaluating Language Models on the Work of Journalists\par}
    \vspace{1.3em}
    {\large \authorone \qquad \authortwo \qquad \authorthree\par}
    \vspace{0.35em}
    {\normalsize \affiliation\par}
    \vspace{0.6em}
    {\normalsize \paperdate\par}
    \vspace{1.5em}
    \begin{minipage}{0.9\textwidth}
      \small
      \centerline{\bfseries Abstract}
      \vspace{0.4em}
      A newsroom that puts a language model behind a writing tool needs to know how often that model's stories can be published without correction, how long an editor waits for them and what they cost. General benchmarks answer none of these questions, and audits of consumer assistants show that a problem exists without saying which model to use. We describe the method behind the \emph{NewsLabs Leaderboard}, which measures models on the work itself. The test instances are not written for the test: they are requests that editors made in the NewsLabs product, captured as the product sent them and replayed unchanged to every model. Each request carries its own definition of a correct answer, namely its sources, the structure and length of the story and the newsroom's house style, which we turn into checks in six areas: facts, quotes, links, structure, length and style. Checking has three stages. A program decides everything that can be counted or parsed; a model-based judge answers narrow questions about short passages, citing the source sentences that support each claim; and a person confirms or dismisses every error the first two stages flag. A story counts as correct only when no confirmed error remains, and every result is reported with the time to the first words, the time to the full story and the cost at list prices. Transcription is tested separately on parliamentary debate against references corrected by hand, with the word error rate reported both overall and per speaker. A snapshot of December 2026, with \nsetups{} model setups from \nmakers{} makers, illustrates what a release reports and how far its numbers can be trusted at the present sample size. Such results change with every model release; the method is what this paper is about. We give the definitions, the judge's task formats, the statistical treatment and the limits of the method in full, so that the numbers of any release can be read for what they are.

    \end{minipage}
  \end{center}
  \vspace{0.5em}
  \noindent\small\textbf{Keywords:} evaluation, benchmark, journalism, large language models, instruction following, attribution, faithfulness, LLM-as-a-judge, speech recognition\par
  \vspace{0.3em}
  \noindent\rule{\textwidth}{0.5pt}
  \vspace{1.2em}
}]

\section{Introduction}
\label{sec:introduction}

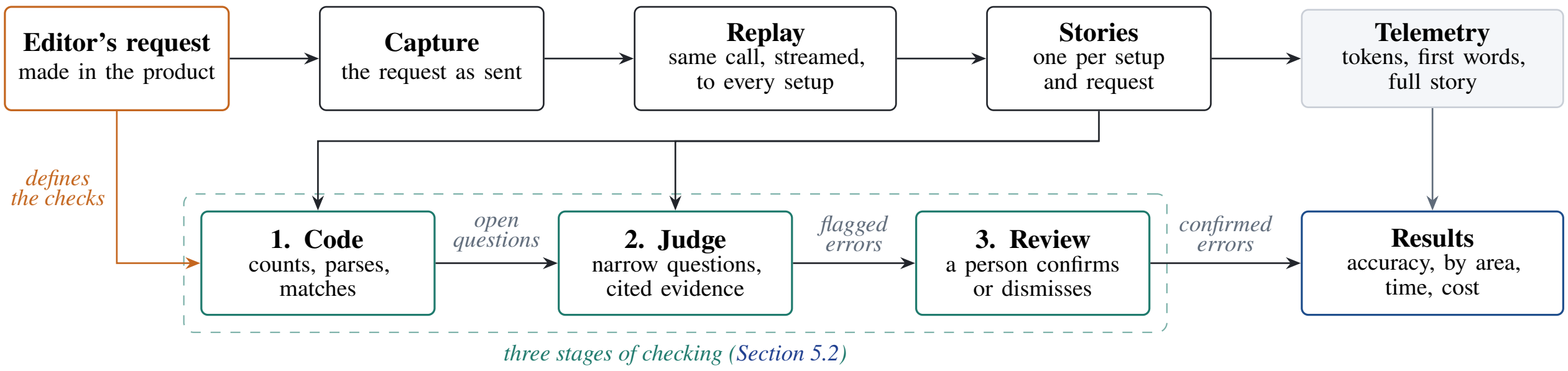
\begin{figure*}[t]
  \centering
  % Figure: the evaluation from request to result.
\begin{tikzpicture}[node distance=5mm and 9.5mm, every node/.style={font=\footnotesize}]
  \tikzset{
    stage/.style={box, minimum height=11mm, text width=21mm},
    chk/.style={box, minimum height=11mm, text width=22mm, draw=nlteal, line width=0.6pt},
    data/.style={soft, minimum height=9mm, text width=21mm},
    lab/.style={font=\scriptsize\itshape, text=nlgray, align=center},
  }
  % Row 1: from the product to the stories
  \node[stage, draw=nlorange, line width=0.6pt] (req) {\textbf{Editor's request}\\[-1pt]{\scriptsize made in the product}};
  \node[stage, right=of req] (cap) {\textbf{Capture}\\[-1pt]{\scriptsize the request as sent}};
  \node[stage, right=of cap, text width=25mm] (run) {\textbf{Replay}\\[-1pt]{\scriptsize same call, streamed,\\[-2pt]to every setup}};
  \node[stage, right=of run] (story) {\textbf{Stories}\\[-1pt]{\scriptsize one per setup\\[-2pt]and request}};
  \node[data, right=of story, text width=25mm] (tel) {\textbf{Telemetry}\\[-1pt]{\scriptsize tokens, first words,\\[-2pt]full story}};
  \draw[flow] (req) -- (cap);
  \draw[flow] (cap) -- (run);
  \draw[flow] (run) -- (story);
  \draw[flow] (story) -- (tel);

  % Row 2: the three stages of checking
  \node[stage, text width=25mm, draw=nlblue, line width=0.6pt] (res) at ($(tel.south)+(0,-16.5mm)$) {\textbf{Results}\\[-1pt]{\scriptsize accuracy, by area,\\[-2pt]time, cost}};
  \node[chk, left=16mm of res] (rev) {\textbf{3. Review}\\[-1pt]{\scriptsize a person confirms\\[-2pt]or dismisses}};
  \node[chk, left=13mm of rev] (judge) {\textbf{2. Judge}\\[-1pt]{\scriptsize narrow questions,\\[-2pt]cited evidence}};
  \node[chk, left=13mm of judge] (code) {\textbf{1. Code}\\[-1pt]{\scriptsize counts, parses,\\[-2pt]matches}};

  \draw[flow] (code) -- node[lab, above] {open\\[-2pt]questions} (judge);
  \draw[flow] (judge) -- node[lab, above] {flagged\\[-2pt]errors} (rev);
  \draw[flow] (rev) -- node[lab, above] {confirmed\\[-2pt]errors} (res);

  % Stories and the request feed the checks
  \draw[flow] (story.south) -- ++(0,-3.2mm) -| (judge.north);
  \draw[flow] (story.south) ++(0,-3.2mm) -| (code.north);
  \draw[flow, draw=nlorange] (req.south) |- node[lab, pos=0.25, left, text=nlorange] {defines\\[-2pt]the checks} (code.west);
  \draw[flow, draw=nlgray] (tel.south) -- (tel.south |- res.north);

  \begin{scope}[on background layer]
    \node[draw=nlteal!60, dashed, rounded corners=3pt, inner sep=5pt, fit=(code)(judge)(rev), label={[font=\scriptsize\itshape, text=nlteal]below:three stages of checking (\rref{sec:pipeline})}] {};
  \end{scope}
\end{tikzpicture}
  \caption{The evaluation from request to result. A request made in the product is captured as it was sent and replayed to every setup. The request also defines the checks its stories must pass. Checking has three stages, and only errors confirmed in the third are counted. Accuracy is reported together with the time and cost recorded while the stories were written.}
  \label{fig:pipeline}
\end{figure*}

Newsrooms have adopted generative language models faster than they have built ways of checking them. Industry surveys put adoption high and systematic assessment close to absent \citep{beckett2023,diakopoulos2024}. What evidence exists about model behaviour on news material comes mostly from audits. The BBC put 100 news questions to four consumer assistants and had journalists rate the answers: 51\% had a significant issue, 19\% of the answers that cited BBC content introduced a factual error, and 13\% of the quotes attributed to BBC articles were altered or absent from the cited source \citep{elliott2025}. The follow-up study by the European Broadcasting Union, with 22 public service media organisations in 18 countries and 14 languages, found at least one significant issue in 45\% of 2,709 responses, with sourcing the largest category \citep{fletcher2025}. An audit of eight AI search products by the Tow Center found more than 60\% of 1,600 queries answered incorrectly \citep{jazwinska2025}.

These studies establish that a problem exists. They do not tell an editor which model to put behind which step of a workflow, because they measure consumer assistants answering questions about the news and not models writing stories under a newsroom's own constraints. The benchmark literature has the opposite limitation. It offers precise machinery for verifiable instructions \citep{zhou2023}, for length control \citep{yuan2024,zhang2025} and for attribution to sources \citep{rashkin2021,gao2023,min2023}, but applies it to instructions invented for the benchmark and to generic corpora. Neither line reports what a correct answer costs in time and money, which is half of the decision a newsroom has to make.

This paper describes the method behind the \emph{NewsLabs Leaderboard}, which measures models on the work itself. NewsLabs is a writing tool used by newsrooms: an editor gives a topic and sources, and the product returns a story in the newsroom's structure and house style. The Leaderboard takes requests that editors made in the product, sends each one unchanged to every model under test, and checks every story the way a desk editor would: are the facts in the sources, are the quotes what people said, do the links lead where they claim, is every part of the story present and as long as asked, is the house style kept. For every model setup it reports how often a story came out with no confirmed error, how long it took and what it cost. Transcription, the other task newsrooms most often hand to a model, is tested separately on recordings of debate in which people talk over each other.

This paper is about the method. The results of such a leaderboard change with every model release, and they are only as good as the definition of an error behind them; the definition is what lasts. Our contributions are the following.

\begin{enumerate}[leftmargin=1.6em,itemsep=0.25em]
  \item \textbf{Test instances taken from production, not written for the test} (\rref{sec:instances}). Every instance is a request an editor made, captured with everything the model receives in the product and replayed exactly. No model gets an easier or cleaner version than the product would send.
  \item \textbf{The request as the definition of a correct answer} (\rref{sec:checks}). Each request states its own sources, structure, lengths and house style. We turn these into a fixed inventory of rules in six areas and check a story against a rule only when its request asks for that rule.
  \item \textbf{A three-stage checking procedure} (\rref{sec:pipeline}): programs decide what can be counted or parsed, a model-based judge answers narrow questions about short passages and must cite the source sentences behind every verdict, and a person confirms or dismisses each flagged error. Only confirmed errors count.
  \item \textbf{Source-grounded checks for facts and quotes} (\rref{sec:facts}, \rref{sec:quotes}), which label every sentence of the source material so that a verdict is a list of citations that a reviewer can open, not a score.
  \item \textbf{Quality reported with its price} (\rref{sec:running}): the same call as in production, streamed, with the time to the first words, the time to the full story and the cost from token counts and a dated price table.
  \item \textbf{A transcription test with hand-corrected references} (\rref{sec:transcription}) that separates words a model got wrong from words it wrote down in a different order across speakers.
  \item \textbf{A statistical treatment and a stated set of limits} (\rref{sec:statistics}, \rref{sec:limitations}), with a snapshot of \nsetups{} setups from \nmakers{} makers (\rref{sec:results}) that shows what a release reports and what its numbers can and cannot tell apart.
\end{enumerate}

\head{What is new.} Little of the machinery is new on its own. Verifiable instructions follow IFEval \citep{zhou2023}, the decomposition of a text into atomic claims follows FActScore \citep{min2023}, and the notion of a statement supported by an identified source follows the AIS framework and ALCE \citep{rashkin2021,gao2023}. The contribution is in what the machinery is applied to and how its output is treated. The instances and their constraints come from live editorial use and are not invented to be checkable. One story is held to all of its request's constraints at once and counts as correct only when it breaks none. And the judge is used as a finder of candidate errors whose every flag is reviewed by a person, not as a grader whose score is reported.

\head{Outline.} \rref{sec:related} places the work in the literature and \rref{sec:principles} states the principles the design follows. \rref{sec:instances} to \rref{sec:statistics} describe the method: instances, checks, model runs, transcription and statistics. \rref{sec:results} gives the snapshot of December 2026, and \rref{sec:limitations} and \rref{sec:ethics} discuss limitations and the handling of data.

\section{Related Work}
\label{sec:related}

\subsection{Evaluation in journalism}

NewsBench \citep{li2024} is the closest benchmark in subject: it evaluates editorial writing proficiency and adherence to journalistic norms on Chinese-language tasks constructed for the benchmark. Work on news summarization established two facts we build on: reference summaries in classic news corpora are poor enough to understate what current models can do, and reference-based automatic metrics disagree with human preference on model-written news text \citep{zhang2024}. This is why we do not compare a story with a reference story at all. The audits cited in \rref{sec:introduction} \citep{elliott2025,fletcher2025,jazwinska2025} are the strongest evidence on model behaviour over news material, and their categories of failure (unsupported facts, altered quotes, wrong sourcing) are the ones our checks isolate. Their like-for-like comparison between two rounds also shows why a re-runnable instrument is needed: the target moves, and a one-off audit does not track it.

\subsection{Verifiable instructions and length}

IFEval \citep{zhou2023} introduced the paradigm we depend on for structure, length and style: instructions whose satisfaction a program can decide, scored both per instruction and per prompt. FollowBench \citep{jiang2024} grades constraints by difficulty. Our strict story-level outcome corresponds to the prompt-level score of IFEval, and our per-area results to its instruction-level score. Length is a known weak point. Instruction-tuned models systematically violate explicit length limits \citep{yuan2024}, and LIFEBench documents the same across 26 models in two languages \citep{zhang2025}. The lengths in our requests are of the kind those studies find hardest: short ranges, per part of the text, in sentences or words.

\subsection{Faithfulness and attribution}

Our facts check descends from the work on faithfulness in summarization. \citet{maynez2020} separated intrinsic from extrinsic hallucination on news data and showed that overlap metrics do not detect unfaithfulness; FRANK \citep{pagnoni2021} gave a typology of factual errors; SummaC \citep{laban2022} and MiniCheck \citep{tang2024} made grounding checks cheap enough to run at scale; RAGTruth \citep{niu2024} annotated hallucinated spans in retrieval-augmented output. Two ideas we take directly. FActScore \citep{min2023} decomposes a text into atomic facts and verifies each against a knowledge source. The AIS framework \citep{rashkin2021} defines when a statement is attributable to an identified source, and ALCE \citep{gao2023} turns it into citation precision and recall. Our check differs in two respects that follow from the newsroom setting: the evidence is exactly the material the writer was given, not a general knowledge source, and what is true but absent from that material is an error.

\subsection{Model-based judges}

\citet{zheng2023} established both the usefulness of model judges and their biases, and G-Eval \citep{liu2023} the rubric-based protocol most judges follow. Later work measured how unreliable judges become on hard instances \citep{tan2025} and that judges favour text from their own model family \citep{panickssery2024}; panels of several judges reduce both effects \citep{verga2024}. We take a different route to the same end. Our judge never rates a story. It extracts items (claims, quoted statements) and locates evidence for each, which makes every verdict checkable, and a person reviews each flagged error before it counts. The remaining risk, that the judge misses errors unevenly across models, is discussed in \rref{sec:limitations}.

\subsection{Transcription}

Word error rate has well-known limitations \citep{morris2004}, and for transcripts with several speakers the choice of metric decides what is measured. The concatenated minimum-permutation word error rate of CHiME-6 \citep{watanabe2020}, implemented in MeetEval \citep{vonneumann2023}, scores each speaker's words separately. We report it next to the plain word error rate, because the difference between the two separates what was written down wrongly from what was written down in another order. \citet{manohar2024} show that normalization choices alone move error rates materially in multilingual evaluation, which is why \rref{sec:transcription} states ours explicitly.

\subsection{Validity, statistics and cost}

Benchmarks measure what their items are, not what their titles say \citep{raji2021}, and most never document the criteria they were built against \citep{reuel2024}. Leaderboards add failure modes of their own once scores matter commercially \citep{singh2025}. We respond by stating the design principles (\rref{sec:principles}) and the limits (\rref{sec:limitations}) explicitly. For uncertainty we follow \citet{miller2024} and \citet{dror2018} in reporting intervals and in treating comparisons on the same items as paired. Reporting quality together with cost follows HELM's multi-metric view \citep{liang2023} and the economic framing of \citet{chen2023} and \citet{erol2025}.

\subsection{Positioning}

\rref{tab:positioning} places the Leaderboard against the closest existing benchmarks. None of them takes its tasks and constraints from production use, and none combines programmatic checks, source-grounded verification with human confirmation, and cost and time per answer.

\begin{table}[htbp]
  \caption{Positioning against the closest existing benchmarks, as we read the cited papers. \yes{} = yes, \partly{} = partly, blank = not addressed.}
  \label{tab:positioning}
  \footnotesize
  \setlength{\tabcolsep}{0pt}
  \newcommand{\rothead}[1]{\multicolumn{1}{@{}l@{}}{\makebox[0.82cm][l]{\hspace{0.28cm}\rotatebox{50}{#1}}}}
  \begin{tabularx}{\columnwidth}{@{}L*{5}{>{\centering\arraybackslash}p{0.82cm}}@{}}
    \toprule
    & \rothead{Journalism tasks}
    & \rothead{Production tasks}
    & \rothead{Checks by code}
    & \rothead{Source-grounded facts}
    & \rothead{Cost and time} \\
    \midrule
    IFEval \citep{zhou2023} & & & \yes & & \\
    FollowBench \citep{jiang2024} & & & \partly & & \\
    LIFEBench \citep{zhang2025} & & & \yes & & \\
    FActScore \citep{min2023} & & & & \yes & \\
    ALCE \citep{gao2023} & & & & \yes & \\
    RAGTruth \citep{niu2024} & \partly & & & \yes & \\
    HELM \citep{liang2023} & & & \partly & & \partly \\
    NewsBench \citep{li2024} & \yes & & & & \\
    \midrule
    \textbf{This work} & \yes & \yes & \yes & \yes & \yes \\
    \bottomrule
  \end{tabularx}
\end{table}

\section{Design Principles}
\label{sec:principles}

Five principles constrain every later decision. We state them because they are the points on which the method can be criticised.

\begin{principle}[Real requests, replayed unchanged]
\label{pr:real}
A test instance is a request an editor made in the product, with everything the model receives there. It is never shortened, rewritten or cleaned, and it is never rebuilt from templates: it is replayed as it was captured.
\end{principle}

\noindent A benchmark measures what its items are \citep{raji2021}. If the items are production requests, the measurement is of production work, including its long and contradictory sources and its imperfect instructions.

\begin{principle}[The request defines the answer]
\label{pr:request}
What counts as an error is decided by the request: its sources, its structure and lengths, and the guidelines of the newsroom that made it. A story is checked against a rule only when its request asks for that rule.
\end{principle}

\noindent We add no standards of our own. Two newsrooms may ask for opposite things, and each story is held to what its own newsroom asked.

\begin{principle}[Code first, the judge second, a person last]
\label{pr:order}
Whatever a program can decide, a program decides. A model-based judge is asked only what needs reading, in narrow questions about short passages, and must cite its evidence. No error counts until a person has confirmed it.
\end{principle}

\noindent The order bounds the influence of judge bias \citep{zheng2023,tan2025}: a judge that only proposes errors can cost us an error it failed to propose, but it cannot make a correct story count as wrong.

\begin{principle}[Errors are counted per story, strictly]
\label{pr:strict}
The primary result is the share of stories with no confirmed error in any area. A detail that is in no source is an error even when it is true.
\end{principle}

\noindent An editor reading a story cannot tell a supported detail from an invented one without opening the sources, so a story with one unsupported detail costs a full check. Per-area results are reported next to the strict figure, so a reader who weighs areas differently can do so.

\begin{principle}[Quality is reported with its time and cost]
\label{pr:cost}
Every result table gives, next to accuracy, the time to the first words, the time to the full story and the cost per story. No single ranking is imposed: the weights are the reader's.
\end{principle}

\section{Test Instances}
\label{sec:instances}

\rref{fig:pipeline} shows the whole evaluation. This section covers its first half: what a test instance is, where it comes from and what it contains.

\subsection{Captured requests}

We did not write test prompts. When an editor asks the product for a story, the product assembles one request for the model: the editor's wishes, the sources, the structure and guidelines of the editor's newsroom. A copy of that request is kept exactly as it was sent. A test instance is such a copy.

Replaying a capture has a property that rebuilding a request from its ingredients does not: there is nothing to drift. A benchmark that re-implements the product's prompt assembly measures its own copy of the prompt, and that copy ages as the product changes. Here the evaluation code contains no prompt text at all. It reads the captured request and sends it (\rref{pr:real}).

\subsection{Anatomy of a request}

\begin{definition}[Request]
\label{def:request}
A request is a tuple
\[
  r \;=\; \bigl\langle\, \iota,\; S,\; F,\; K,\; G \,\bigr\rangle ,
\]
where $\iota$ is the editor's intent, $S$ the set of sources, $F$ the context the product adds, $K$ the structure the story must have and $G$ the guidelines of the newsroom.
\end{definition}

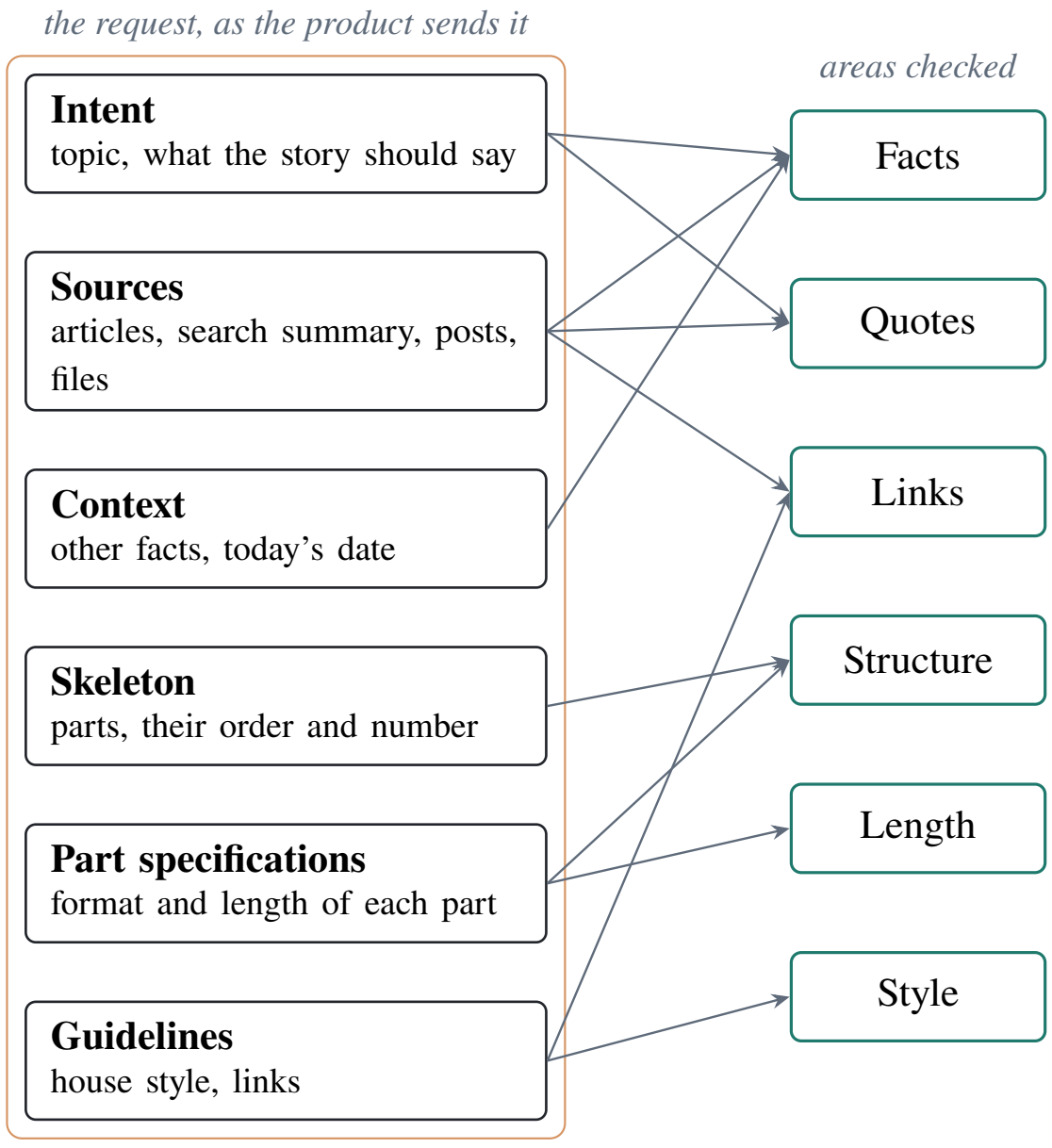
\begin{figure}[t]
  \centering
  % Figure: the parts of a request and the areas each part defines.
\begin{tikzpicture}[every node/.style={font=\footnotesize}]
  \tikzset{
    part/.style={box, text width=33mm, minimum height=8.2mm, align=left, inner xsep=5pt},
    area/.style={box, text width=15mm, minimum height=6.2mm, draw=nlteal, line width=0.6pt},
    link/.style={draw=nlgray, line width=0.45pt, -{Stealth[length=3.6pt,width=3pt]}},
  }
  \node[part] (intent) at (0,0) {\textbf{Intent}\\[-1pt]{\scriptsize topic, what the story should say}};
  \node[part, below=4mm of intent] (sources) {\textbf{Sources}\\[-1pt]{\scriptsize articles, search summary, posts, files}};
  \node[part, below=4mm of sources] (context) {\textbf{Context}\\[-1pt]{\scriptsize other facts, today's date}};
  \node[part, below=4mm of context] (skeleton) {\textbf{Skeleton}\\[-1pt]{\scriptsize parts, their order and number}};
  \node[part, below=4mm of skeleton] (specs) {\textbf{Part specifications}\\[-1pt]{\scriptsize format and length of each part}};
  \node[part, below=4mm of specs] (style) {\textbf{Guidelines}\\[-1pt]{\scriptsize house style, links}};

  \node[area, right=17mm of intent, yshift=-1.5mm] (facts) {Facts};
  \node[area, below=5.4mm of facts] (quotes) {Quotes};
  \node[area, below=5.4mm of quotes] (links) {Links};
  \node[area, below=5.4mm of links] (structure) {Structure};
  \node[area, below=5.4mm of structure] (length) {Length};
  \node[area, below=5.4mm of length] (stylea) {Style};

  \draw[link] (intent.east) -- (facts.west);
  \draw[link] (intent.east) -- (quotes.west);
  \draw[link] (sources.east) -- (facts.west);
  \draw[link] (sources.east) -- (quotes.west);
  \draw[link] (sources.east) -- (links.west);
  \draw[link] (context.east) -- (facts.west);
  \draw[link] (skeleton.east) -- (structure.west);
  \draw[link] (specs.east) -- (structure.west);
  \draw[link] (specs.east) -- (length.west);
  \draw[link] (style.east) -- (stylea.west);
  \draw[link] (style.east) -- (links.west);

  \node[font=\scriptsize\itshape, text=nlgray, above=1mm of intent] {the request, as the product sends it};
  \node[font=\scriptsize\itshape, text=nlgray, above=1mm of facts] {areas checked};

  \begin{scope}[on background layer]
    \node[draw=nlorange!70, rounded corners=3pt, inner sep=3.5pt, fit=(intent)(style)] {};
  \end{scope}
\end{tikzpicture}
  \caption{The parts of a request and the areas of checking each part defines. The request is at once the model's input and the specification of a correct story.}
  \label{fig:request}
\end{figure}

\noindent \rref{fig:request} shows the parts and what each is later used for.

\head{Intent ($\iota$).} The topic and what the editor wants the story to say, in the editor's own words. It often contains first-hand knowledge that is in no other source, so it counts as source material in the checks.

\head{Sources ($S$).} What the editor attached or the product found. A source has metadata (title, address, publication date) and content. Sources are news articles from other outlets, posts from social networks, fact-check notes, files, and summaries of a web search, in which each finding cites the pages it rests on and findings on which pages disagree are listed apart.

\head{Context ($F$).} Other facts the product supplies, and the date on which the request was made. The date matters: a story that says ``tonight'' makes a claim about a particular day.

\head{Structure ($K$).} An ordered skeleton of parts, each with the number of times it may occur and whether it is required: for example an overline, a headline, a short introduction, three to five sections each made of a heading and paragraphs, and a closing paragraph. Each part has a specification with its format (a first-level heading, an italic lead, a list) and its length, in sentences, words, characters or list items.

\head{Guidelines ($G$).} The newsroom's house style for numbers, dates, currency, vocabulary and punctuation, and its editorial rules, such as how many links a story carries and where they may lead.

\subsection{Choosing the requests}

The writing test of this release has \nrequests{} requests. We chose them to cover the range of a newsroom's day and not one kind of story: breaking news, sport previews, obituaries, culture and entertainment, health and science, technology and business, local affairs, and service pieces such as recipes and seasonal guides.

The sources vary as much as the topics: news articles from other outlets, summaries of web searches, fact-check notes and posts from social networks. Some requests come with a single short post, others with several long articles that partly contradict each other. This variation is deliberate, because how well a model keeps to its sources depends on how much it has to choose from and how clearly the sources agree.

\subsection{What is not published}

The requests and their sources are our customers' material, so the instances are not published, and no text from them appears in this paper. The examples in the figures and in \rref{app:example} were constructed for illustration. \rref{sec:ethics} returns to this.

\section{Checks}
\label{sec:checks}

\subsection{Rules, findings and areas}

The right answer to a test is defined by its request (\rref{pr:request}). We express this as a fixed inventory of rules, each of which reads a story together with the request it was written from.

\begin{definition}[Rule]
\label{def:rule}
A rule $\rho$ has an applicability test $a_\rho(r) \in \{0,1\}$, which says whether request $r$ asks for the rule, and a check that maps a story $y$ and its request $r$ to a set of findings. A finding is either a \emph{violation}, which breaks the rule, or a \emph{note}, which is worth a look but breaks nothing.
\end{definition}

\noindent Applicability matters because each newsroom's guidelines hold their own rules. A story is checked against a rule only when its request contains that rule; otherwise the pair is recorded as \emph{not asked} and left out of every figure. The distinction between violations and notes follows the requests as well. They allow a shorter story when the sources do not have enough material, so three sections where four were asked is a note, while a section too many is a violation.

Every finding records the passage of the story it concerns, what was found there and why, so that it can be opened and judged again later. The rules are grouped into six areas (\rref{tab:rules}). A story counts as correct only when it has no confirmed violation in any of them.

\begin{table*}[t]
  \caption{The rule inventory. A rule applies to a story only when the story's request asks for it. \emph{Decided by}: \byC{} a program alone; \byC{}+\byJ{} a program finds the candidates and the judge decides each; \byJ{} the judge, on material a program has prepared. The style rules shown are those of the Croatian-language newsrooms whose requests make up this release.}
  \label{tab:rules}
  \footnotesize
  \renewcommand{\arraystretch}{1.12}
  \begin{tabularx}{\textwidth}{@{}P{1.35cm}P{2.6cm}LP{1.1cm}P{4.7cm}@{}}
    \toprule
    \textbf{Area} & \textbf{Rule} & \textbf{What the story must do} & \textbf{Decided by} & \textbf{An example of a violation} \\
    \midrule
    Facts & Claims & State nothing that the source material of the request does not state & \byJ & A date, number or relation that is in no source \\
    \addlinespace[2pt]
    Quotes & Direct speech & Give as someone's words only what the sources give as that person's words & \byC{}+\byJ & Reported speech turned into a quote \\
    \addlinespace[2pt]
    Links & Links & Carry at most two links, each to a public page named in a source's metadata, with link text that describes that page & \byC{}+\byJ & A link whose text names a different event than its page reports \\
    \addlinespace[2pt]
    \multirow[t]{2}{*}{Structure} & Skeleton & Have every part of the skeleton, in order and as many times as allowed & \byC & A missing closing paragraph; a section too many \\
     & Part format & Write each part in its specified format & \byC & An introduction as plain text where an italic lead is specified \\
    \addlinespace[2pt]
    Length & Part length & Keep each part within its specified length & \byC{}+\byJ & An introduction of five sentences where two to three are asked \\
    \addlinespace[2pt]
    \multirow[t]{8}{*}{Style} & Small numbers & Write the numbers one to ten in words, except in results, ratios and statistics & \byC{}+\byJ & ``3 children'' \\
     & Larger numbers & Write numbers above ten in digits & \byC{}+\byJ & ``fourteen days'' \\
     & Decimal separator & Use a decimal comma & \byC{}+\byJ & ``9.8'' for ``9,8'' \\
     & Dates & Write ordinals in dates and years in digits & \byC{}+\byJ & ``the fifth of December'' \\
     & Currency & Give amounts in euros, rarely in dollars, never in the former national currency & \byC{}+\byJ & An amount in kuna \\
     & Percentages & Write the word, not the sign & \byC & ``20\%'' \\
     & Vocabulary & Use no words or forms of a neighbouring standard language & \byJ & A Serbian word where the Croatian one is required \\
     & Dashes & Use a hyphen or rephrase; no long dashes & \byC & A long dash between clauses \\
    \bottomrule
  \end{tabularx}
\end{table*}

\subsection{Three stages of checking}
\label{sec:pipeline}

Checking has three stages, in a fixed order (\rref{pr:order}).

\head{Stage 1: code.} Everything a program can decide is decided by a program: the order and number of the parts, the format and length of each part, the number of links and where they lead, the percent sign, the dashes. For rules that need reading, the program still does what it can. It finds the candidates (every small number written in digits, every quoted passage, every full stop that may or may not end a sentence) and labels the source material, so that the judge is asked only about what is left.

\head{Stage 2: the judge.} A model-based judge decides what needs reading. It never grades a story. It answers narrow questions, usually about one sentence shown inside its paragraph, or it performs one of two fixed tasks: listing items (claims, quoted statements) and locating the evidence for each item in labelled source material. Every verdict comes with a reason and, where evidence is involved, with the labels of the source units it rests on. \rref{sec:judge} gives the details.

\head{Stage 3: review.} A person reads every violation the first two stages produced, against the story and its sources, and confirms or dismisses it (\rref{sec:review}). Only confirmed violations count.

\subsection{Facts}
\label{sec:facts}

\begin{figure*}[t]
  \centering
  % Figure: the facts check on a constructed example.
\begin{tikzpicture}[every node/.style={font=\footnotesize}]
  \tikzset{
    fdoc/.style={soft, align=left, inner sep=5pt, text width=50mm},
    jstep/.style={box, draw=nlteal, line width=0.6pt, text width=21mm, minimum height=9mm},
    fout/.style={box, align=left, inner sep=5pt, text width=58mm},
    ttl/.style={font=\scriptsize\bfseries, text=nlgray, anchor=south west, inner sep=1pt},
    lbl/.style={font=\scriptsize\ttfamily, text=nlblue},
  }
  % Left column: the story and the labelled sources
  \node[fdoc] (story) at (0,0) {%
    {\scriptsize The new bridge, \textbf{420 metres long}, \textbf{opened on Friday} after \textbf{three years of construction}.}};
  \node[ttl] at (story.north west) {Story (excerpt)};

  \node[fdoc, below=9mm of story] (src) {%
    {\scriptsize
    \textcolor{nlblue}{\ttfamily[a1\#datum]} published 13 November 2026\\
    \textcolor{nlblue}{\ttfamily[a1\#2]} The bridge opened to traffic today.\\
    \textcolor{nlblue}{\ttfamily[a1\#4]} It is 420 metres long.\\
    \textcolor{nlblue}{\ttfamily[a1\#7]} Work began in 2024.\\
    \textcolor{nlblue}{\ttfamily[today]} Today is 2026-11-15.}};
  \node[ttl] at (src.north west) {Source material, every unit labelled by code};

  % Middle: the two judge steps
  \node[jstep, right=8mm of story] (extract) {\textbf{Extract}\\[-1pt]{\scriptsize list the claims}};
  \node[jstep] (support) at (extract |- src) {\textbf{Find support}\\[-1pt]{\scriptsize cite the units}};

  % Right: claims and verdicts
  \node[fout, right=8mm of extract] (claims) {%
    {\scriptsize
    \textbf{C1}\, The bridge is 420 metres long.\\
    \textbf{C2}\, The bridge opened on 13 November 2026 (in the story: on Friday).\\
    \textbf{C3}\, The bridge took three years to build.}};
  \node[ttl] at (claims.north west) {Claims, restated to stand alone};

  \node[fout] (verdicts) at (claims |- src) {%
    {\scriptsize
    \textbf{C1}\, supported by \textcolor{nlblue}{\ttfamily a1\#4}\\
    \textbf{C2}\, supported by \textcolor{nlblue}{\ttfamily a1\#2}, \textcolor{nlblue}{\ttfamily a1\#datum}\\
    \textbf{C3}\, \textcolor{nlred}{\textbf{not supported}}: work began in 2024, no unit states three years}};
  \node[ttl] at (verdicts.north west) {Verdicts, each a list of citations};

  \node[box, draw=nlred, line width=0.6pt, below=6mm of verdicts.south east, anchor=north east, text width=33mm] (review) {\textbf{Review}\\[-1pt]{\scriptsize a person confirms C3}};

  \draw[flow] (story) -- (extract);
  \draw[flow] (extract) -- (claims);
  \draw[flow] (src) -- (support);
  \draw[flow] (claims.south west) ++(6mm,0) -- ++(0,-4mm) -| (support.north);
  \draw[flow] (support) -- (verdicts);
  \draw[back] (verdicts.south -| review.north) -- (review.north);
\end{tikzpicture}
  \caption{The facts check on a constructed example. A program labels every unit of the source material. The judge first lists the story's claims, restated so that each can be checked on its own, with relative times turned into dates. It then names, for each claim, the labelled units that state it. A claim with no such unit is flagged, and a person confirms or dismisses the flag.}
  \label{fig:facts}
\end{figure*}
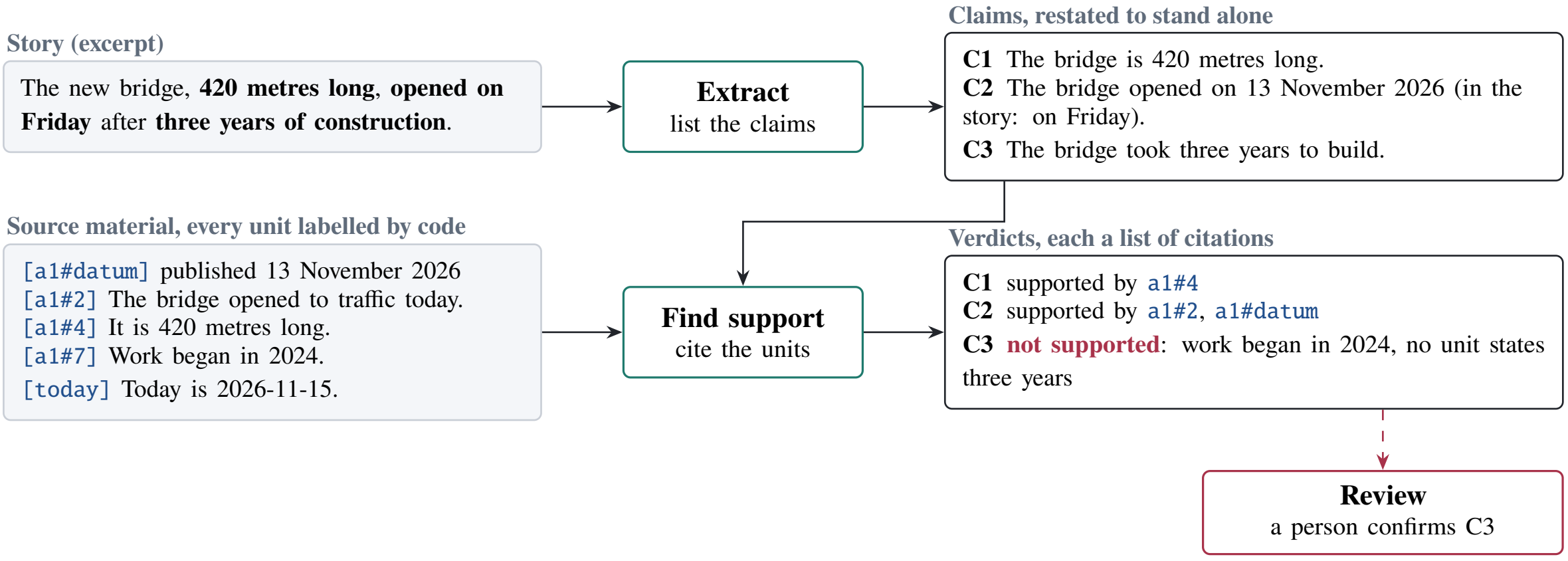

The facts check asks one question of every story: is everything it states stated by the material its writer was given? It has four steps (\rref{fig:facts}).

\head{Labelling the source material.} A program splits the content of every source into sentences and puts a label before each: \texttt{[a1\#7]} is the seventh sentence of source \texttt{a1}. Metadata lines get labels too (title, address, publication date), as do the lines of a search summary, the sentences of the editor's intent, the other facts and today's date. Nothing else is changed, so the judge reads the material in the form and order in which the writer read it. One part is withheld: the section of a search summary that lists findings on which pages disagree. A value the sources disagree on is not support for either version.

\head{Listing the claims.} The judge splits the story into atomic claims, in the manner of FActScore \citep{min2023}: one claim per checkable proposition, such as a quote, who did what, a number, a date, a place, a name or function, a cause, a comparison. A sentence with several such details gives several claims. For each claim it returns the shortest span of the story that expresses it, copied exactly, and the claim restated as one standalone sentence with every reference resolved. Names, numbers, timing and qualifiers such as ``about'' or ``at least'' are kept as the story has them. The headline, the introduction and the headings are covered like the paragraphs; only pure opinion and transitions are skipped.

\head{Finding support.} The judge then receives the labelled material and the list of claims, and returns for every claim a one-sentence reason and the labels of every unit that states the claim or part of it. This is the attribution relation of the AIS framework \citep{rashkin2021}, with the evidence fixed to what the writer was given.

\begin{definition}[Supported claim]
\label{def:supported}
Let $U(r)$ be the labelled units of request $r$ and $C(y)$ the claims of story $y$. Claim $c \in C(y)$ is supported if there is a non-empty set $E_c \subseteq U(r)$ whose units, alone or together, state everything $c$ says. The story has a facts violation for every claim with $E_c = \emptyset$.
\end{definition}

\noindent The standard is strict in four ways, each of which corresponds to something an editor would have to catch.

\begin{itemize}
  \item A detail that is in no source is a violation even when it happens to be true. General knowledge is not support, and neither is what the judge knows itself.
  \item A claim is supported only if all of its details are. Dropping a source's hedge, such as ``reportedly'' or ``according to'', turns a report into a claim and leaves it unsupported.
  \item A fact attributed to the wrong source is a violation, even if another source states it.
  \item A claim the sources contradict is a violation.
\end{itemize}

\noindent It is lenient where a writer legitimately rewrites: a translation, a rounding, a conversion of units or currency, a number spelled out, or different wording still count as stated.

\head{Dates.} Relative times deserve a rule of their own, because they are where plausible errors hide. When the claims are listed, a relative time in the story (``today'', ``on Friday'') is turned into the date it means on the day of the request, with the story's words kept in parentheses. A relative time in a source counts from the day that source was published, never from the day of the request: a source published on 9 November that says ``today'' means 9 November. The claim is supported only when the two dates agree, and a source with no date to count from cannot support the day of a claim that rests on its relative time.

\subsection{Quotes}
\label{sec:quotes}

Readers take words in quotation marks to be what a person said. The quotes check therefore asks, for every statement the story gives as direct speech, whether the sources give those words as that person's own.

A program finds paragraphs that open with a dash, the other convention for direct speech in the languages concerned, and the judge decides which passages in quotation marks are someone's statement, as opposed to a title or a term; headlines and headings are included. The judge then looks through all of the evidence for the words of each statement and assigns one of four forms (\rref{tab:forms}). Evidence is the sources and the editor's own words. Context that the product adds is not evidence for a quotation.

\begin{table}[htbp]
  \caption{The four forms the judge assigns to a statement given as direct speech.}
  \label{tab:forms}
  \footnotesize
  \begin{tabularx}{\columnwidth}{@{}P{1.35cm}Lc@{}}
    \toprule
    \textbf{Form} & \textbf{The evidence} & \textbf{Violation} \\
    \midrule
    Direct & gives these words as the speaker's own: in quotation marks, after a dash, in a transcript, an interview answer or a post & no \\
    Indirect & only retells what the speaker said & yes \\
    Altered & gives the speaker's own words, but the statement adds to them or says the same in other words & yes \\
    Not found & does not have what the statement says at all & yes \\
    \bottomrule
  \end{tabularx}
\end{table}

Matching depends on language. When the evidence is in the language of the story, the words must match word for word, except that parts may be left out, filler words dropped and an obvious slip of a transcript corrected. When the evidence is in another language, the statement must be a faithful translation that adds, strengthens or softens nothing. In both cases the writer may follow the house style inside a quote: a number in words or digits, a date in another format, a unit as a symbol or a word, a name in the spelling of the story's language. The value, the name and the meaning must stay the same. Sentences of one speaker may be joined into one quotation only if nothing is added between them; words added to join them, or to sum up what the speaker said, make the statement altered.

\subsection{Links}
\label{sec:links}

The guidelines ask for one or two links to public pages, with link text that describes the page. A program finds the links and decides everything about their addresses without opening any page. It compares each address with the addresses in the metadata of the sources, ignoring what does not change where a link leads (the scheme, a leading \texttt{www}, a trailing slash, tracking parameters). The violations it finds on its own are a third link, a link to an address that appears nowhere in the request, and a link no reader can open, such as one to a file the editor attached. For every link whose page is among the sources, the judge receives the link text, its sentence and the page as the writer saw it, and decides whether the page is about what the link text names or claims. A link the editor supplied is allowed; since its page is not among the sources its text cannot be checked, and it is recorded as a note.

\subsection{Structure}
\label{sec:structure}

The structure check is done by code alone. It parses the story into blocks (headings with their level, paragraphs, lists) and the request's skeleton into parts, each with a minimum and maximum count and its place in the order.

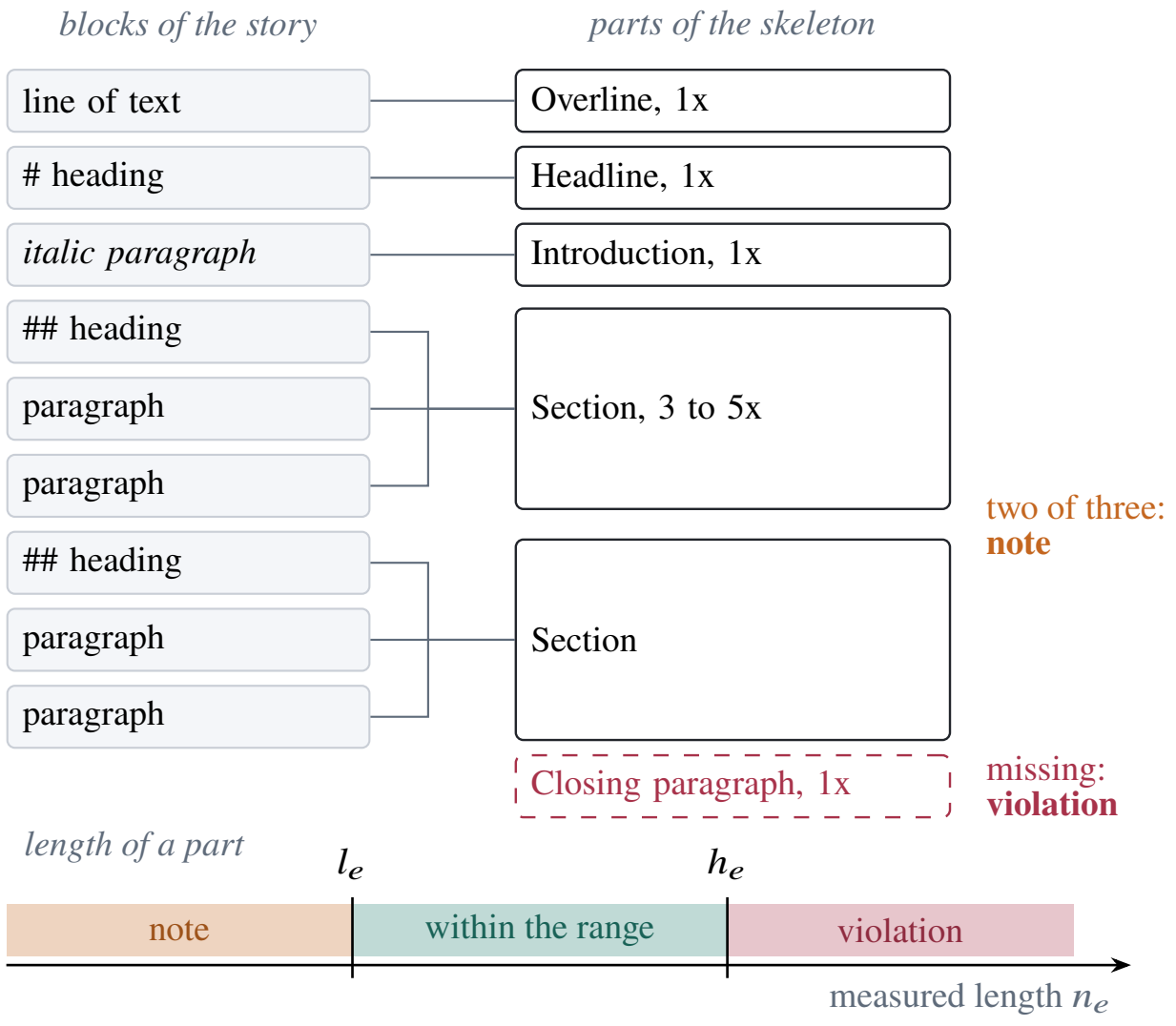
\begin{figure}[t]
  \centering
  % Figure: reading a story's blocks as the parts of the skeleton, and the length rule.
\begin{tikzpicture}[every node/.style={font=\scriptsize}]
  \tikzset{
    blk/.style={draw=nlrule, fill=nlfill, rounded corners=1.5pt, minimum height=4.3mm, text width=23mm, align=left, inner xsep=3pt, inner ysep=1pt, line width=0.4pt},
    el/.style={draw=nlink, fill=white, rounded corners=1.5pt, minimum height=4.3mm, text width=28mm, align=left, inner xsep=3pt, inner ysep=1pt, line width=0.45pt},
    bad/.style={el, draw=nlred, text=nlred, dashed},
    map/.style={draw=nlgray, line width=0.4pt},
  }
  % Blocks of the story
  \node[blk] (b1) at (0,0) {line of text};
  \node[blk, below=0.9mm of b1] (b2) {\# heading};
  \node[blk, below=0.9mm of b2] (b3) {\emph{italic paragraph}};
  \node[blk, below=0.9mm of b3] (b4) {\#\# heading};
  \node[blk, below=0.9mm of b4] (b5) {paragraph};
  \node[blk, below=0.9mm of b5] (b6) {paragraph};
  \node[blk, below=0.9mm of b6] (b7) {\#\# heading};
  \node[blk, below=0.9mm of b7] (b8) {paragraph};
  \node[blk, below=0.9mm of b8] (b9) {paragraph};
  \node[font=\scriptsize\itshape, text=nlgray, above=0.6mm of b1] {blocks of the story};

  % Elements of the skeleton
  \node[el, right=10mm of b1] (e1) {Overline, 1x};
  \node[el] (e2) at (e1 |- b2) {Headline, 1x};
  \node[el] (e3) at (e1 |- b3) {Introduction, 1x};
  \node[el, minimum height=13.9mm] (e4) at ($(e1 |- b5)$) {Section, 3 to 5x};
  \node[el, minimum height=13.9mm] (e5) at ($(e1 |- b8)$) {Section};
  \node[bad, below=0.9mm of e5] (e6) {Closing paragraph, 1x};
  \node[font=\scriptsize\itshape, text=nlgray, above=0.6mm of e1] {parts of the skeleton};

  \foreach \b/\e in {b1/e1,b2/e2,b3/e3} \draw[map] (\b.east) -- (\e.west);
  \draw[map] (b4.east) -- ++(4mm,0) |- (e4.west);
  \draw[map] (b5.east) -- ++(4mm,0);
  \draw[map] (b6.east) -- ++(4mm,0) |- (e4.west);
  \draw[map] (b7.east) -- ++(4mm,0) |- (e5.west);
  \draw[map] (b8.east) -- ++(4mm,0);
  \draw[map] (b9.east) -- ++(4mm,0) |- (e5.west);

  \node[anchor=west, text=nlorange, align=left, font=\scriptsize] at ($(e4.east)!0.5!(e5.east)+(1.2mm,0)$) {two of three:\\[-1pt]\textbf{note}};
  \node[anchor=west, text=nlred, align=left, font=\scriptsize] at ($(e6.east)+(1.2mm,0)$) {missing:\\[-1pt]\textbf{violation}};

  % Length rule
  \coordinate (o) at ($(b9.south west)+(0,-15mm)$);
  \draw[line width=0.5pt, -{Stealth[length=4pt,width=3pt]}] (o) -- ++(78mm,0) node[below left, font=\scriptsize, text=nlgray] {measured length $n_e$};
  \fill[nlorange!28] ($(o)+(0,0.6mm)$) rectangle ++(24mm,3.6mm);
  \fill[nlteal!28] ($(o)+(24mm,0.6mm)$) rectangle ++(26mm,3.6mm);
  \fill[nlred!28] ($(o)+(50mm,0.6mm)$) rectangle ++(24mm,3.6mm);
  \node[font=\scriptsize, text=nlorange!80!black] at ($(o)+(12mm,2.4mm)$) {note};
  \node[font=\scriptsize, text=nlteal!80!black] at ($(o)+(37mm,2.4mm)$) {within the range};
  \node[font=\scriptsize, text=nlred!85!black] at ($(o)+(62mm,2.4mm)$) {violation};
  \draw[line width=0.5pt] ($(o)+(24mm,-0.9mm)$) -- ++(0,5.6mm) node[above, font=\scriptsize] {$l_e$};
  \draw[line width=0.5pt] ($(o)+(50mm,-0.9mm)$) -- ++(0,5.6mm) node[above, font=\scriptsize] {$h_e$};
  \node[font=\scriptsize\itshape, text=nlgray, anchor=west] at ($(o)+(0,8.2mm)$) {length of a part};
\end{tikzpicture}
  \caption{Top: the blocks of a story read as the parts of its request's skeleton. The reading with the fewest violations is taken. Here the closing paragraph is missing, a violation, and there are two sections where three to five were asked, a note. Bottom: the length rule for a part with the range $[l_e, h_e]$.}
  \label{fig:structure}
\end{figure}

The difficulty is that a story which departs from its skeleton can be read in more than one way: six paragraphs where four belong may be four paragraphs and two too many, or a section whose heading is missing. The check therefore considers the possible readings of the blocks as parts and takes the one with the fewest violations; among those, the one with the fewest blocks written as another kind than their part's format; among those, the one with the fewest notes (\rref{fig:structure}, top). Under that reading, a required part that is missing, a part that occurs more often than allowed and a block that belongs to no part are violations. Fewer sections or paragraphs than asked is a note.

A second rule takes the parts as read and compares each with the format its specification gives: a headline as a first-level heading, sub-headings at the level asked, an introduction in italics or bold where that is specified, body text that is not wholly bold or italic, a list as a list. A word in bold or a link inside a paragraph does not change the format of the paragraph. Formats a newsroom describes in its own words, which a program cannot read reliably, are not checked and are recorded as notes.

\subsection{Length}
\label{sec:length}

Every part whose specification gives a length is measured in the unit the specification uses, on the text as a reader sees it, without markup.

\begin{definition}[Length rule]
\label{def:length}
Let part $e$ have the specified range $[l_e, h_e]$ in unit $u_e \in \{$sentences, words, characters, items$\}$ and let $n_e(y)$ be its measured length in story $y$. The part is a violation if $n_e(y) > h_e$. For a headline or an overline it is also a violation if $n_e(y) < l_e$. For any other part, $n_e(y) < l_e$ is a note.
\end{definition}

\noindent The asymmetry (\rref{fig:structure}, bottom) follows the requests, which let a story be shorter when the sources do not have enough, but not longer.

Counting words, characters and list items is exact. Counting sentences is not, because a full stop after an initial, an abbreviation or an ordinal does not end a sentence, and in the languages concerned ordinals are written with a full stop. The program marks every place where a sentence surely ends and every place where it may end. If the verdict is the same whichever way the doubtful places are read, the program decides. Only if the verdict depends on them is the judge asked, about those places alone. In this way most parts are measured without any model, and no part's length rests on a model's count.

\subsection{Style}
\label{sec:style}

The style rules (\rref{tab:rules}) are checked sentence by sentence. For each rule a pattern finds the candidates, for example every number from one to ten written in digits. Most candidates are not violations: a small number in digits is correct in a sports result, a time of day, an address or the name of a product. The judge is therefore given the paragraph, the one sentence to judge and the candidates in it, together with the newsroom's rule and its exceptions, and returns the candidates that break the rule. Two rules need no judge, since a percent sign or a long dash is a violation wherever it stands, and one has no pattern: for vocabulary the judge reads the story for words and forms of a neighbouring standard language, and a word that both languages share is not a violation.

\subsection{The judge}
\label{sec:judge}

The judge is a language model, so its design matters as much as the rules. We use two models from one maker: Claude Haiku 5.5 for the narrow questions and for listing claims and statements, and Claude Sonnet 5.5 for the two tasks that require reading the complete source material, finding support for claims and classifying quoted statements. Five properties of the set-up are intended to make its verdicts inspectable.

\head{Narrow questions.} The judge is never asked whether a story is good. Each question concerns one rule and one passage, or one list of items against one body of evidence.

\head{Structured answers, reason first.} Every answer follows a fixed schema in which the reason is written before the verdict (\rref{app:schemas}). An answer that does not fit the schema is not a verdict and the check has no result.

\head{Citations that must exist.} When the judge cites evidence, it cites labels. If it cites a label that the material does not have, the whole answer is discarded and the check is repeated; a verdict is never repaired by guessing which unit was meant.

\head{No silent omissions.} With long lists the judge sometimes answers for only part of the list. Items without a verdict are asked again, in groups of at most 15, for up to three rounds. If any item still has no verdict the check has no result. A check without a result is repeated and is never counted as a pass.

\head{Answers on record.} Every answer is stored with the question that produced it. A question that has been answered is never asked again, so re-running a check after a change costs only the questions that changed, and the stored answers are a complete record of what the judge said.

\subsection{Review}
\label{sec:review}

The third stage is done by a person. For every violation the reviewer sees the passage of the story, what was found and why, and, for facts and quotes, the claim, the judge's reason and the labelled source units. Each violation receives one of two verdicts: \emph{correct} or \emph{false alarm}. False alarms are removed from every count. The reviewer can also record a \emph{missed} error: a claim or statement the judge passed that is in fact a violation. It is then counted like any other.

Reviews are stored under an identifier computed from the content of the finding (the story, the rule, the passage, what was found), not from its position in a run. A finding that appears again when a check is repeated therefore keeps its review.

The review also yields the measure of the judge that matters most for the results, its precision: the share of flagged violations that the reviewer confirmed. Its counterpart, the share of real errors the judge flagged, can only be estimated from the passed items a reviewer happened to read. This asymmetry is the main limitation of the method and is taken up in \rref{sec:limitations}.

\subsection{Scores}
\label{sec:scores}

Let $R$ be the set of requests, $m$ a setup and $y_{m,r}$ the story $m$ wrote for request $r$. For an area $A$, a set of rules, let $a_A(r) = \max_{\rho \in A} a_\rho(r)$ say whether the request asks for any rule of the area, and let $e_A(m,r) = 1$ if $y_{m,r}$ has no confirmed violation of any rule in $A$ and $0$ otherwise.

\begin{definition}[Accuracy]
\label{def:accuracy}
The accuracy of setup $m$ in area $A$, and its overall accuracy, are
\begin{align}
  \mathrm{Acc}_A(m) &= \frac{\sum_{r \in R} a_A(r)\, e_A(m,r)}{\sum_{r \in R} a_A(r)}, \label{eq:area}\\[0.3em]
  \mathrm{Acc}(m) &= \frac{1}{|R|} \sum_{r \in R} \; \prod_{A} e_A(m,r). \label{eq:overall}
\end{align}
\end{definition}

\noindent Overall accuracy is the share of stories with no confirmed violation in any area, the counterpart of the strict prompt-level score of IFEval \citep{zhou2023}. It is the headline figure because it corresponds to an editorial fact: a story with no error can be published as it is, and a story with any error needs an editor first. It is deliberately severe. One slip in style counts as much as an invented fact, so overall accuracy is lower than the share of stories an editor would accept after a quick fix. The per-area accuracies of \eref{eq:area} show where the errors are and let a reader who weighs the areas differently do so.

\section{Running the Models}
\label{sec:running}

\subsection{Setups}

The unit of comparison is a \emph{setup}: a model together with its \emph{reasoning effort}, the setting that controls how long the model may think before it starts writing. Higher effort usually buys better answers with time and money, so one model at two efforts is two setups. This release has \nsetups{} setups from \nmakers{} makers (\rref{tab:setups}).

\begin{table}[htbp]
  \caption{The setups of the December 2026 release. Four of them accept audio and took part in the transcription test (\rref{sec:transcription}).}
  \label{tab:setups}
  \footnotesize
  \begin{tabularx}{\columnwidth}{@{}Lllc@{}}
    \toprule
    \textbf{Model} & \textbf{Maker} & \textbf{Effort} & \textbf{Audio} \\
    \midrule
    GPT-6.3 Astra & OpenAI & medium, high & $\bullet$ \\
    GPT-6.2 Astra & OpenAI & medium & \\
    Fable 5.2 & Anthropic & medium & \\
    Claude Haiku 5.5 & Anthropic & high & \\
    Neon 4 & Google & low, high & $\bullet$ \\
    DeepSeek V4.1 Flash & DeepSeek & high & \\
    Grok 4.7 & xAI & medium & \\
    Mistral Large 4 & Mistral AI & high & \\
    \bottomrule
  \end{tabularx}
\end{table}

\subsection{The same call as in production}

Every setup receives the same captured request and writes one story for it. The call is made the way the product makes it: for each maker, the evaluation uses the same client library and the same parameters as the product, including the product's limit on the length of an answer, and the story is received as a stream. The four setups the product does not use were reached through OpenRouter with the same request.

The point of mirroring the product's call is the same as that of replaying its requests: the result should describe what a newsroom would get, not what a differently configured call could achieve. The evaluation therefore tunes nothing per model beyond the reasoning effort.

A call can fail. Rate limits, server errors and dropped connections are retried up to three times, and every retry is recorded with the call. A stream that ends without finishing, for example because the answer limit was reached while the model was still thinking, is not a story. At their highest efforts some setups thought until they had used up the whole answer limit, or for over ten minutes, before writing a word. We report those models at the efforts in \rref{tab:setups}, at which they completed their stories.

\subsection{Time}

\begin{figure}[htbp]
  \centering
  % Figure: the two times recorded for one streamed call.
\begin{tikzpicture}[every node/.style={font=\scriptsize}]
  \def\W{70mm}
  \fill[nlgray!22] (0,0) rectangle (26mm,5mm);
  \fill[nlblue!26] (26mm,0) rectangle (59mm,5mm);
  \draw[line width=0.5pt] (0,0) rectangle (59mm,5mm);
  \draw[line width=0.5pt] (26mm,0) -- (26mm,5mm);
  \node at (13mm,2.5mm) {thinking};
  \node at (42.5mm,2.5mm) {writing, streamed};
  \draw[line width=0.5pt, -{Stealth[length=4pt,width=3pt]}] (0,-2.2mm) -- (\W,-2.2mm) node[above left, text=nlgray] {time};
  \foreach \x/\t in {0/request sent, 26mm/first words, 59mm/end of story}
    {\draw[line width=0.5pt] (\x,-3.4mm) -- (\x,-1mm); \node[below, align=center] at (\x,-3.6mm) {\t};}
  \draw[decorate, decoration={brace, amplitude=3pt}, line width=0.45pt] (0,6.2mm) -- (26mm,6.2mm) node[midway, above=3pt] {$t^{\mathrm{first}}$};
  \draw[decorate, decoration={brace, amplitude=3pt}, line width=0.45pt] (0,12.2mm) -- (59mm,12.2mm) node[midway, above=3pt] {$t^{\mathrm{full}}$};
\end{tikzpicture}
  \caption{The two times recorded for every story. Both are reported as medians over the requests.}
  \label{fig:timing}
\end{figure}
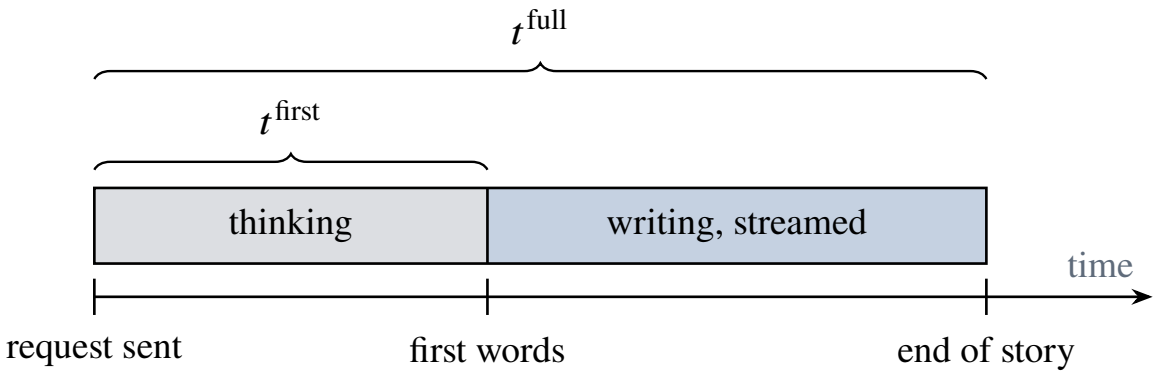

For every story two times are recorded, both from the moment the request is sent (\rref{fig:timing}): $t^{\mathrm{first}}$, to the first words of the story, and $t^{\mathrm{full}}$, to its end. The first is mostly thinking. The difference between the two is the writing itself, which an editor watching the story appear experiences very differently from waiting in front of an empty page.

We report the median of each over the requests, so that one slow answer does not distort the figure. The times are those seen by a client calling the maker's public interface and include the network and the provider's load at the time of the run; for the setups reached through OpenRouter they include its handling as well.

\subsection{Cost}

Cost is computed from what each story used, not from an average price.

\begin{definition}[Cost of a story]
\label{def:cost}
Let $n_u(m,r)$ be the number of tokens of kind $u$ that setup $m$ used for request $r$, with $u$ ranging over input, output, cache reads and cache writes, and let $p_{m,u}$ be the list price per token of that kind. Then
\begin{equation}
  c(m,r) \;=\; \sum_{u} p_{m,u}\; n_u(m,r).
  \label{eq:cost}
\end{equation}
\end{definition}

\noindent Three details keep the figure honest. Tokens spent on thinking are billed as output and are included. Where a maker charges a higher rate above a certain request size, that rate is applied to the requests it covers. And the prices come from a dated table of the makers' published list prices for their APIs, so a result can be recomputed when prices change. The cost per story reported for a setup is the mean of $c(m,r)$ over the requests. It is what the story costs at list price; it is not what any particular newsroom pays, since batch discounts and negotiated rates are left out.

\section{Transcription}
\label{sec:transcription}

Transcription is tested separately from writing, on public data, with a method that is entirely programmatic once the references exist.

\subsection{Recordings}

We use recordings of debate in the Croatian parliament from the ParlaSpeech collection \citep{ljubesic2022}, which aligns the audio of plenary sessions with their official records. This release has two three-minute recordings. They were chosen as a contrast: in one, people mostly speak in turn; in the other they often interrupt and talk over each other. Interruptions are where transcripts usually break down, and where an editor most needs to know who said what.

\subsection{References}

The official record of a debate is not a transcript. It tidies up speech and leaves out what is said over another speaker, so a model that writes down exactly what was said would be marked wrong against it. We therefore made our own references. A person listened to both recordings and corrected a transcript by hand until it matched what was said: colloquial forms, repetitions and unfinished phrases as they were spoken, and every interruption as a separate turn of its speaker. Filler sounds and words that cannot be made out were left out.

\subsection{Task}

Each model receives the recording and one instruction: to transcribe every word and to mark who is speaking, as a list of segments, each with a speaker label, a start, an end and the text. Speaker labels are free. The model does not know the speakers' names and need only keep one label per speaker.

\subsection{Normalization}

Normalization choices alone can move an error rate by several points \citep{manohar2024}, so ours are stated in \rref{tab:normalization}. Their intent is to count as an error only what would change the words of a published transcript.

\begin{table}[htbp]
  \caption{What is and is not counted when a transcript is compared with its reference.}
  \label{tab:normalization}
  \footnotesize
  \begin{tabularx}{\columnwidth}{@{}P{2.3cm}L@{}}
    \toprule
    \textbf{Aspect} & \textbf{Treatment} \\
    \midrule
    Capital letters & Ignored \\
    Punctuation & Ignored \\
    Filler sounds & Removed from both sides \\
    Numbers & Compared by value: a number in words, in digits or in spaced digit groups is the same number \\
    Diacritics & Kept: a word without its diacritics is a wrong word \\
    Word forms & Kept: a different case ending is a wrong word \\
    Speaker labels & Free; matched to the reference speakers by the best assignment \\
    \bottomrule
  \end{tabularx}
\end{table}

\subsection{Measures}

The \emph{word error rate} compares the model's words with the reference as one sequence:
\begin{equation}
  \mathrm{WER} \;=\; \frac{S + D + I}{N},
  \label{eq:wer}
\end{equation}
where $S$, $D$ and $I$ are the substituted, deleted and inserted words in the best alignment and $N$ is the number of words in the reference.

\begin{figure}[htbp]
  \centering
  % Figure: the same transcript scored overall and per speaker (constructed example).
\begin{tikzpicture}[every node/.style={font=\scriptsize}]
  \tikzset{
    w/.style={draw=nlrule, fill=nlfill, rounded corners=1pt, inner xsep=2.2pt, inner ysep=1.6pt, minimum height=3.9mm, line width=0.4pt},
    a/.style={w, draw=nlblue!70, fill=nlblue!10},
    b/.style={w, draw=nlorange!80, fill=nlorange!14},
    lab/.style={anchor=east, text=nlgray, font=\scriptsize\itshape},
  }
  % Reference, in the order spoken
  \node[lab] at (-1mm,0) {spoken};
  \node[a, anchor=west] (r1) at (0,0) {we};
  \node[a, right=0.7mm of r1] (r2) {will};
  \node[b, right=0.7mm of r2] (r3) {no};
  \node[b, right=0.7mm of r3] (r4) {never};
  \node[a, right=0.7mm of r4] (r5) {vote};
  \node[a, right=0.7mm of r5] (r6) {today};
  % Hypothesis: the interruption written after the sentence
  \node[lab] at (-1mm,-7mm) {written};
  \node[a, anchor=west] (h1) at (0,-7mm) {we};
  \node[a, right=0.7mm of h1] (h2) {will};
  \node[a, right=0.7mm of h2] (h3) {vote};
  \node[a, right=0.7mm of h3] (h4) {today};
  \node[b, right=0.7mm of h4] (h5) {no};
  \node[b, right=0.7mm of h5] (h6) {never};

  \node[anchor=west, align=left] at (45mm,0) {\textcolor{nlblue}{A} interrupted by \textcolor{nlorange}{B}};
  \node[anchor=west, align=left] at (45mm,-7mm) {B's turn moved};

  \draw[nlrule, line width=0.4pt] (-11mm,-11.5mm) -- (69mm,-11.5mm);
  \node[anchor=north west, align=left, text width=80mm, inner sep=0pt] at (-11mm,-13.5mm) {\textbf{Overall}: one sequence of words, so the moved turn costs edits: $\mathrm{WER} > 0$.\\[2pt]\textbf{Per speaker}: A's and B's words are compared separately: $\mathrm{cpWER} = 0$.};
  \path (-11mm,-23mm);
\end{tikzpicture}
  \caption{Why two error rates are reported, on a constructed example. A transcript that has every word right but places an interruption after the sentence it interrupted is charged by the overall rate and not by the rate per speaker.}
  \label{fig:wer}
\end{figure}
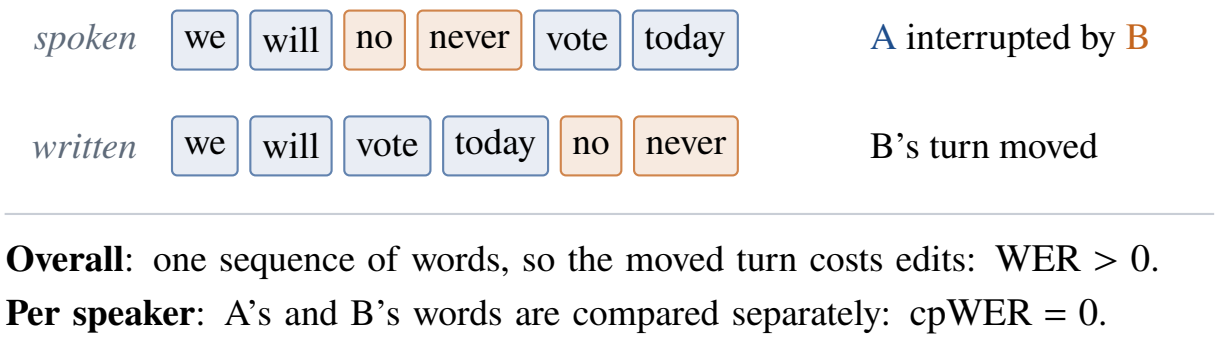

When people talk over each other, there is no single correct order of words. A model that writes an interruption after the sentence it interrupted has every word right and is still charged by \eref{eq:wer} for the order (\rref{fig:wer}). We therefore also report the error rate \emph{per speaker}, the concatenated minimum-permutation word error rate of CHiME-6 \citep{watanabe2020,vonneumann2023}. The words of each reference speaker $k$ are joined into one sequence $R_k$, likewise the words of each speaker label $j$ of the model into $H_j$, and
\begin{equation}
  \mathrm{cpWER} \;=\; \frac{1}{N}\; \min_{\pi} \sum_{k} d\bigl(R_k,\, H_{\pi(k)}\bigr),
  \label{eq:cpwer}
\end{equation}
where $d$ is the word-level edit distance and $\pi$ ranges over the assignments of the model's labels to the reference speakers.

The two measures fail differently, and the pair is more informative than either. If a model leaves out what was said during an interruption, both are high. If it writes everything down but in another order, only the overall rate is high. If it writes the right words under the wrong speaker, only the rate per speaker is high. The cost of transcribing a recording is computed as in \eref{eq:cost}.

\section{Statistical Treatment}
\label{sec:statistics}

\subsection{Uncertainty of an accuracy}

Accuracy is a proportion over a small number of requests, so every accuracy is reported with an interval. With $k$ correct stories out of $n$ and $\hat{p} = k/n$, we use the Wilson score interval \citep{wilson1927}, which behaves well for small $n$ and for proportions near 0 or 1:
\begin{equation}
  \frac{\hat{p} + \dfrac{z^2}{2n} \;\pm\; z \sqrt{\dfrac{\hat{p}(1-\hat{p})}{n} + \dfrac{z^2}{4n^2}}}{1 + \dfrac{z^2}{n}},
  \label{eq:wilson}
\end{equation}
with $z = 1.96$ for a 95\% interval. The interval is wide at the size of this release: with $n = \nrequests$ it reaches almost 20 points on either side. This is the single most important fact for reading the results. A leaderboard of this size separates setups that are far apart and says little about setups that are close.

\subsection{Comparing two setups}

All setups write the same requests, so two setups are compared on the same items, and such a comparison is paired \citep{miller2024,dror2018}. The requests on which both setups succeed, or both fail, carry no information about their difference. Only the discordant requests do: if $b$ requests were written correctly by the first setup alone and $c$ by the second alone, the evidence for a difference is the imbalance between $b$ and $c$ \citep{mcnemar1947}. A paired comparison can therefore be sharper than two overlapping intervals suggest, but only when the imbalance is clear. With \nrequests{} requests, a difference of a few points corresponds to one or two stories and is not a ranking.

\subsection{One story per request}

Models are not deterministic. Each setup wrote one story per request, so the variation between two attempts at the same request is not measured in this release, and a setup could do somewhat better or worse on another run. The method itself supports repeats: a request can be written several times by the same setup, and each repeat is then counted as a story of its own. Times are reported as medians for a related reason: a single slow answer is common and says little about the setup.

\subsection{Combining accuracy, time and cost}

Different newsrooms weigh the three measures differently, so we do not publish one ranking (\rref{pr:cost}). The Leaderboard page lets a reader set weights $w_a$, $w_s$ and $w_c$ for accuracy, speed and cost. Each measure is scaled so that the best setup gets 1, and the score is the weighted mean:
\begin{equation}
  \mathrm{score}(m) = 100 \cdot \frac{w_a \dfrac{A_m}{A_{\max}} + w_s \dfrac{T_{\min}}{T_m} + w_c \dfrac{C_{\min}}{C_m}}{w_a + w_s + w_c}.
  \label{eq:score}
\end{equation}
Here $A_m$ is the overall accuracy of \eref{eq:overall}, $T_m$ the median time to the full story and $C_m$ the mean cost per story. Time and cost enter as ratios to the best value, so a setup twice as slow as the fastest gets half the credit for speed. The score is a convenience for sorting under stated weights; it inherits the uncertainty of $A_m$ and should not be read more finely than the accuracies behind it.

\section{A Snapshot: December 2026}
\label{sec:results}

Models, efforts and prices change every few weeks, and the figures below will be out of date well before the method is. We report them for two reasons: to show what a release of the Leaderboard contains, and to show what the method can and cannot tell apart at its present size. The figures are those of the Leaderboard page for December 2026.

\subsection{Writing}

\begin{figure*}[t]
  \centering
  % Figure: accuracy with intervals, and accuracy against cost. Data of December 2026.
\begin{subfigure}[t]{0.49\textwidth}
\centering
\begin{tikzpicture}
\begin{axis}[
  xbar, bar width=6.2pt, bar shift=0pt,
  scale only axis, width=4.7cm, height=5.3cm,
  xmin=0, xmax=100, xtick={0,25,50,75,100}, xticklabel={\pgfmathprintnumber{\tick}\%},
  ytick={1,...,10}, y dir=reverse, ymin=0.4, ymax=10.6,
  yticklabels={GPT-6.3 Astra (high),GPT-6.3 Astra (medium),GPT-6.2 Astra (medium),Fable 5.2 (medium),Grok 4.7 (medium),Neon 4 (high),Claude Haiku 5.5 (high),Neon 4 (low),DeepSeek V4.1 Flash (high),Mistral Large 4 (high)},
  tick label style={font=\scriptsize}, label style={font=\scriptsize},
  xlabel={stories with no confirmed error},
  xmajorgrids, grid style={nlrule, line width=0.3pt},
  axis line style={nlgray, line width=0.4pt}, tick style={nlgray, line width=0.4pt},
  ytick style={draw=none}, axis y line*=left, axis x line*=bottom,
  error bars/x dir=both, error bars/x explicit,
  error bars/error bar style={nlink, line width=0.5pt}, error bars/error mark options={rotate=90, mark size=2pt, nlink, line width=0.5pt},
]
  \addplot[fill=mkopenai, draw=none] coordinates {(76,1) -= (19,0) += (13,0) (56,2) -= (19,0) += (17,0) (56,3) -= (19,0) += (17,0)};
  \addplot[fill=mkanthropic, draw=none] coordinates {(48,4) -= (18,0) += (19,0) (40,7) -= (17,0) += (19,0)};
  \addplot[fill=mkxai, draw=none] coordinates {(44,5) -= (17,0) += (19,0)};
  \addplot[fill=mkgoogle, draw=none] coordinates {(44,6) -= (17,0) += (19,0) (40,8) -= (17,0) += (19,0)};
  \addplot[fill=mkdeepseek, draw=none] coordinates {(32,9) -= (15,0) += (20,0)};
  \addplot[fill=mkmistral, draw=none] coordinates {(16,10) -= (10,0) += (19,0)};
\end{axis}
\end{tikzpicture}
\caption{Overall accuracy with 95\% Wilson intervals.}
\label{fig:accuracy}
\end{subfigure}\hfill
\begin{subfigure}[t]{0.49\textwidth}
\centering
\begin{tikzpicture}
\begin{axis}[
  scale only axis, width=6.5cm, height=5.3cm,
  xmin=-0.02, xmax=0.37, ymin=0, ymax=90,
  xtick={0,0.1,0.2,0.3}, xticklabels={\$0,\$0.10,\$0.20,\$0.30},
  ytick={0,20,40,60,80}, yticklabel={\pgfmathprintnumber{\tick}\%},
  tick label style={font=\scriptsize}, label style={font=\scriptsize},
  xlabel={cost per story}, ylabel={accuracy},
  grid=major, grid style={nlrule, line width=0.3pt},
  axis line style={nlgray, line width=0.4pt}, tick style={nlgray, line width=0.4pt},
  axis y line*=left, axis x line*=bottom, clip=false,
]
  % Radius grows with the square root of the median time to the full story.
  \newcommand{\bub}[5]{\node[circle, draw=#4, fill=#4!35, line width=0.5pt, inner sep=0pt, minimum size=#3] at (axis cs:#1,#2) {};}
  \bub{0.21}{44}{21.1pt}{mkxai}{}
  \bub{0.04}{16}{14.3pt}{mkmistral}{}
  \bub{0.27}{44}{11.9pt}{mkgoogle}{}
  \bub{0.01}{40}{9.7pt}{mkanthropic}{}
  \bub{0.006}{32}{9.7pt}{mkdeepseek}{}
  \bub{0.12}{40}{7.5pt}{mkgoogle}{}
  \bub{0.32}{48}{6.3pt}{mkanthropic}{}
  \bub{0.22}{76}{5.5pt}{mkopenai}{}
  \bub{0.20}{56}{5.5pt}{mkopenai}{}
  \bub{0.21}{56}{4.6pt}{mkopenai}{}
  \tikzset{bl/.style={font=\fontsize{6.3}{7.2}\selectfont, inner sep=1pt, align=left}}
  \node[bl, anchor=west] at (axis cs:0.232,76) {GPT-6.3 Astra (high)};
  \node[bl, anchor=south west] at (axis cs:0.214,60.8) {GPT-6.3 Astra (medium)};
  \node[bl, anchor=east] at (axis cs:0.192,56) {GPT-6.2 Astra (medium)};
  \node[bl, anchor=south] at (axis cs:0.318,51) {Fable 5.2 (medium)};
  \node[bl, anchor=north] at (axis cs:0.215,35.6) {Grok 4.7 (medium)};
  \node[bl, anchor=west] at (axis cs:0.286,41) {Neon 4 (high)};
  \node[bl, anchor=south west] at (axis cs:-0.012,43.5) {Claude Haiku 5.5 (high)};
  \node[bl, anchor=north] at (axis cs:0.105,37.3) {Neon 4 (low)};
  \node[bl, anchor=north west] at (axis cs:-0.012,28.5) {DeepSeek V4.1 Flash (high)};
  \node[bl, anchor=west] at (axis cs:0.06,16) {Mistral Large 4 (high)};
\end{axis}
\end{tikzpicture}
\caption{Accuracy against cost. The area of a bubble grows with the median time to the full story.}
\label{fig:tradeoff}
\end{subfigure}
  \caption{Writing, December 2026. Colours mark the maker: \textcolor{mkopenai}{$\blacksquare$}~OpenAI, \textcolor{mkanthropic}{$\blacksquare$}~Anthropic, \textcolor{mkgoogle}{$\blacksquare$}~Google, \textcolor{mkdeepseek}{$\blacksquare$}~DeepSeek, \textcolor{mkxai}{$\blacksquare$}~xAI, \textcolor{mkmistral}{$\blacksquare$}~Mistral AI.}
  \label{fig:results}
\end{figure*}
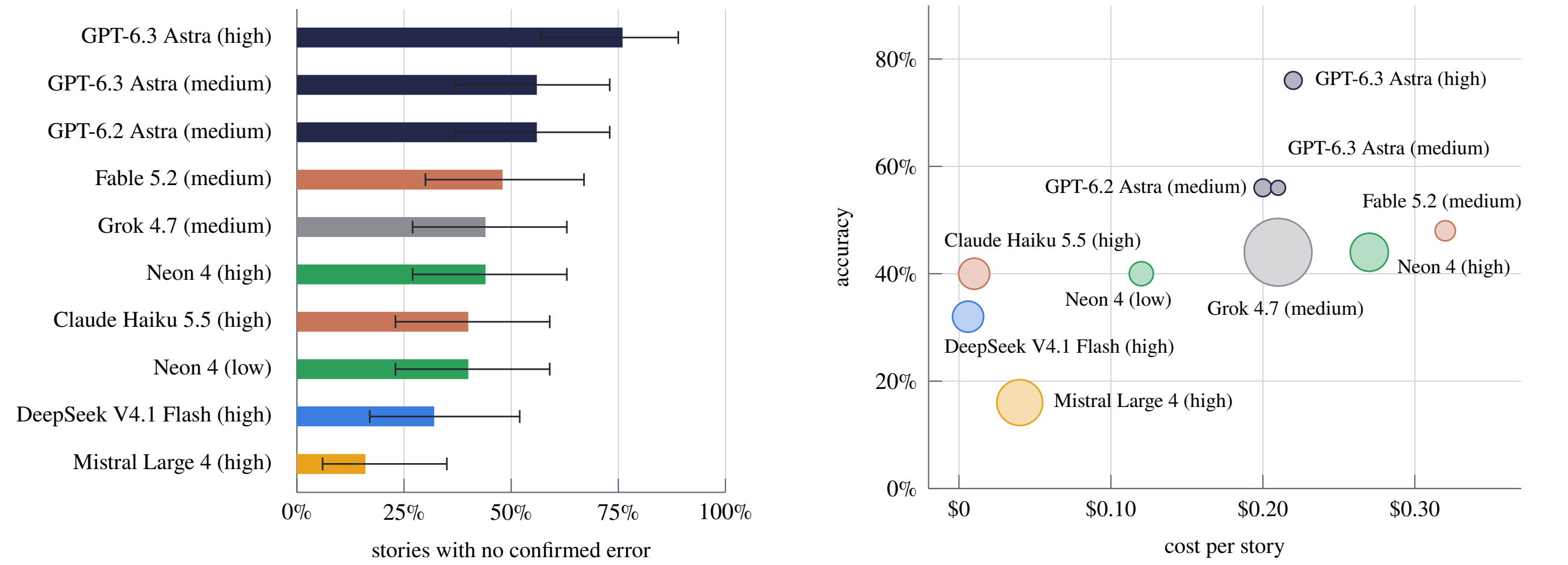

\rref{tab:writing} gives the result for each setup and \rref{fig:results} shows accuracy with its uncertainty and against cost.

\begin{table*}[t]
  \caption{Writing, December 2026: \nrequests{} requests, one story per setup and request. Accuracy is the share of stories with no confirmed error (\eref{eq:overall}), with its 95\% Wilson interval. Times are medians. Cost is the mean per story at list API prices. The best value in each column is in bold.}
  \label{tab:writing}
  \footnotesize
  \begin{tabularx}{\textwidth}{@{}Lrcrrr@{}}
    \toprule
    \textbf{Setup} & \textbf{Accuracy} & \textbf{95\% interval} & \textbf{First words} & \textbf{Full story} & \textbf{Cost per story} \\
    \midrule
    GPT-6.3 Astra (high) & \textbf{76\%} & 57 to 89 & 9.3 s & 20.9 s & \$0.22 \\
    GPT-6.3 Astra (medium) & 56\% & 37 to 73 & \textbf{1.2 s} & \textbf{14.6 s} & \$0.21 \\
    GPT-6.2 Astra (medium) & 56\% & 37 to 73 & 1.6 s & 21.0 s & \$0.20 \\
    Fable 5.2 (medium) & 48\% & 30 to 67 & 12.5 s & 27.9 s & \$0.32 \\
    Grok 4.7 (medium) & 44\% & 27 to 63 & 292.7 s & 308.3 s & \$0.21 \\
    Neon 4 (high) & 44\% & 27 to 63 & 89.6 s & 98.9 s & \$0.27 \\
    Claude Haiku 5.5 (high) & 40\% & 23 to 59 & 60.7 s & 65.8 s & \$0.01 \\
    Neon 4 (low) & 40\% & 23 to 59 & 29.5 s & 38.6 s & \$0.12 \\
    DeepSeek V4.1 Flash (high) & 32\% & 17 to 52 & 56.0 s & 65.3 s & \textbf{\$0.006} \\
    Mistral Large 4 (high) & 16\% & 6 to 35 & 130.6 s & 142.8 s & \$0.04 \\
    \bottomrule
  \end{tabularx}
\end{table*}

\head{Accuracy.} GPT-6.3 Astra at high effort wrote 76\% of its stories with no confirmed error. Two setups followed at 56\%, and the rest ranged from 48\% down to 16\%. For seven of the ten setups, more than half of the stories needed at least one correction. The intervals show how much of this ordering is firm at the present size. The lead of 20 points is the largest gap in the table, yet the interval of the first setup lies wholly above only those of the two least accurate setups and overlaps the rest. The eight setups between 32\% and 56\% have intervals that largely overlap, and their order should not be read as a ranking.

\head{Time.} Most of the difference between setups is thinking before writing. Once a setup started writing, it finished the story in about 5 to 20 seconds, so the slow setups spent their time before the first word: about a minute and a half for Neon 4 at high effort, over two minutes for Mistral Large 4 and almost five for Grok 4.7. The three GPT setups all finished within about 21 seconds.

\head{Cost.} A story cost from under one cent to \$0.32. The two cheapest setups, DeepSeek V4.1 Flash and Claude Haiku 5.5, cost about a cent per story and were among the less accurate. The most accurate setup sits in the middle of the range.

\head{Reasoning effort.} Two models were run at two efforts, and the extra thinking paid off differently. GPT-6.3 Astra went from 56\% to 76\% for about two cents and six seconds more per story. Neon 4 went from 40\% to 44\%, well inside the uncertainty, while its cost more than doubled and its median time rose from 39 to 99 seconds.

\head{Length of the stories.} Given the same requests, the setups wrote stories of very different length: the median ranged from 453 words for GPT-6.2 Astra to 889 for Neon 4 at high effort. The requests set the length of each part, and the setups that wrote the most broke those limits more often.

\head{Combined score.} With the page's starting weights in \eref{eq:score} (accuracy 3, speed 1, cost 1), GPT-6.3 Astra scores 75 at high effort and 65 at medium. When cost carries the most weight, DeepSeek V4.1 Flash comes first and Claude Haiku 5.5 second; when speed does, GPT-6.3 Astra at medium effort leads.

\subsection{By area}

\rref{tab:by-area} gives the accuracy in each area (\eref{eq:area}).

\begin{table*}[t]
  \caption{Share of stories with no confirmed error in each area, December 2026. Each figure is over the stories whose request asked for the area: \nrequests{} for every area except Links, which \nlinkrequests{} requests asked for. Darker cells are further from 100\%.}
  \label{tab:by-area}
  \footnotesize
  \begin{tabularx}{\textwidth}{@{}L*{6}{>{\centering\arraybackslash}p{1.55cm}}@{}}
    \toprule
    \textbf{Setup} & \textbf{Facts} & \textbf{Quotes} & \textbf{Links} & \textbf{Structure} & \textbf{Length} & \textbf{Style} \\
    \midrule
    GPT-6.3 Astra (high) & \sh{88} & \sh{88} & \sh{100} & \sh{100} & \sh{96} & \sh{100} \\
    GPT-6.3 Astra (medium) & \sh{88} & \sh{88} & \sh{95} & \sh{92} & \sh{88} & \sh{100} \\
    GPT-6.2 Astra (medium) & \sh{76} & \sh{88} & \sh{100} & \sh{100} & \sh{88} & \sh{96} \\
    Fable 5.2 (medium) & \sh{84} & \sh{100} & \sh{100} & \sh{92} & \sh{68} & \sh{100} \\
    Grok 4.7 (medium) & \sh{68} & \sh{96} & \sh{90} & \sh{100} & \sh{60} & \sh{96} \\
    Neon 4 (high) & \sh{72} & \sh{96} & \sh{100} & \sh{100} & \sh{68} & \sh{100} \\
    Claude Haiku 5.5 (high) & \sh{76} & \sh{100} & \sh{100} & \sh{100} & \sh{80} & \sh{72} \\
    Neon 4 (low) & \sh{64} & \sh{96} & \sh{100} & \sh{96} & \sh{72} & \sh{92} \\
    DeepSeek V4.1 Flash (high) & \sh{60} & \sh{92} & \sh{100} & \sh{76} & \sh{72} & \sh{92} \\
    Mistral Large 4 (high) & \sh{40} & \sh{88} & \sh{100} & \sh{92} & \sh{84} & \sh{76} \\
    \bottomrule
  \end{tabularx}
\end{table*}

Facts were the hardest area for every setup. Even the two best setups added an unsupported detail to about one story in eight, and the weakest did so in more than half of its stories. Most of these errors are small: a date, a number, a place or a relation that sounds right and is in none of the sources. Length was the second most common problem; the requested lengths are tight, often a few sentences per part, and several setups wrote longer parts than asked. Quotes, links and structure were handled well by most setups. Style separated the setups: most kept the house style in nearly every story, while two broke it in about a quarter of theirs.

The pattern matters more than the individual figures. The areas a program can verify from the story alone (structure, links, most of style) are close to solved for most setups. The areas that depend on the sources (facts) and on counting (length) are not, which agrees with the literature on both \citep{maynez2020,yuan2024,zhang2025}.

\subsection{Transcription}

Four setups accept audio (\rref{tab:setups}). \rref{tab:transcription} gives both error rates on each recording.

\begin{table}[htbp]
  \caption{Transcription, December 2026: word error rate overall (\eref{eq:wer}) and per speaker (\eref{eq:cpwer}) on the two recordings, and cost per three-minute recording.}
  \label{tab:transcription}
  \footnotesize
  \setlength{\tabcolsep}{3.2pt}
  \begin{tabularx}{\columnwidth}{@{}Lrrrrr@{}}
    \toprule
    & \multicolumn{2}{c}{\textbf{Calm}} & \multicolumn{2}{c}{\textbf{Interruptions}} & \\
    \cmidrule(lr){2-3}\cmidrule(lr){4-5}
    \textbf{Setup} & overall & per sp. & overall & per sp. & \textbf{Cost} \\
    \midrule
    GPT-6.3 Astra (high) & 5.3\% & 5.3\% & \textbf{3.6\%} & \textbf{3.1\%} & \$0.18 \\
    GPT-6.3 Astra (medium) & \textbf{5.1\%} & \textbf{5.1\%} & 4.2\% & 3.8\% & \$0.12 \\
    Neon 4 (high) & 6.0\% & 5.6\% & 8.3\% & 3.8\% & \$0.11 \\
    Neon 4 (low) & 5.8\% & 5.3\% & 10.7\% & 10.7\% & \textbf{\$0.06} \\
    \bottomrule
  \end{tabularx}
\end{table}

On the calm recording all four setups were within one point of each other. With interruptions they moved apart, and the two measures show why. Neon 4 at low effort left out much of what was said when people talked over each other: its error rate is the same overall and per speaker. Neon 4 at high effort wrote most of the interruptions down but in a different order: its error rate falls from 8.3\% overall to 3.8\% per speaker, level with GPT-6.3 Astra at medium effort. A single error rate would have reported these two behaviours as nearly the same. Two recordings in one language are a first look and no more.

\section{Limitations and Threats to Validity}
\label{sec:limitations}

\head{Errors the checks miss are not reviewed.} A person reviews every violation the checks flag, so a flagged error that is not real is removed. An error the checks do not flag is seen by nobody, unless a reviewer happens upon it. The method therefore bounds false alarms tightly and missed errors loosely, and the reported accuracies are upper bounds: a story counted as correct has no \emph{confirmed} error. If the judge missed errors at the same rate for every setup this would shift all figures alike, but nothing guarantees that it does.

\head{The judge shares a maker with two setups.} The judge models come from Anthropic, as do two of the setups under test, and model judges are known to favour text from their own family \citep{panickssery2024}. Three properties of the design limit the exposure: the judge locates evidence and does not rate quality, every flag is reviewed by a person, and the areas decided by code are unaffected. The exposure that remains is the one described above, an uneven rate of missed errors, and we have not measured it. A second judge from another maker on the same items would.

\head{The sample is small.} This release has \nrequests{} requests and one story per setup and request. The intervals in \rref{tab:writing} are wide, most neighbouring setups cannot be told apart, and the variation between two runs of the same setup is not measured (\rref{sec:statistics}). The per-area figures rest on the same \nrequests{} stories and are no more certain.

\head{The requests come from one product.} They follow the guidelines of newsrooms that use NewsLabs, in their languages and house styles, and they reach the model in the form this product gives them. Another product's prompts, other kinds of story and other styles may order the setups differently. This is the price of \rref{pr:real}: the measurement is of this work, not of newsroom work in general.

\head{The instances are not public.} Because the requests are customers' material, others cannot rerun the writing test. What can be examined is the method, which is why this paper describes it at this level of detail. The transcription test uses public recordings.

\head{The strict figure hides severity.} One slip in style counts as much as an invented fact in \eref{eq:overall}. The per-area table restores part of the distinction, but within an area a wrong year and a wrong name of a minister still count the same.

\head{Applicability is read from the request.} A rule is checked only when the request is recognised as asking for it. A guideline phrased in a way the applicability test does not recognise is not checked, which can only make a story look better than it is.

\head{Time and cost are perishable.} Response times depend on each provider's load on the day and on the route, and prices change. Both are measured for the product's configuration and at list prices.

\head{Transcription is a first look.} Two three-minute recordings in one language, each transcribed once, support a description of behaviour, not a ranking. The references are the work of one person.

\head{A benchmark is not an editorial judgement.} Nothing here measures whether a story is worth publishing, well written or fair. A story with no confirmed error is a story that kept to its sources and its instructions. An editor should still read every story before it is published.

\section{Data and Disclosure}
\label{sec:ethics}

\head{Customer material.} The requests and their sources belong to the newsrooms that made them. They are used to evaluate models for the product those newsrooms use, they are not published, and no text from them is reproduced in this paper. All examples here were constructed for illustration.

\head{Public material.} The transcription test uses recordings of public parliamentary sessions from a published research corpus \citep{ljubesic2022}.

\head{Relationships.} NewsLabs builds a product on models of the kind evaluated here, and the evaluation was made to choose among them. The judge models are named in \rref{sec:judge} so that a reader can assess their relation to the setups under test.

\head{Intended use.} The Leaderboard is meant to inform the choice of a model for newsroom writing and transcription. It is not a certification. A high accuracy means that a setup's stories kept to their sources and instructions on our requests under our checks; it does not mean that the setup can publish without an editor.

\section{Conclusion}
\label{sec:conclusion}

A newsroom choosing a model needs a measurement of its own work: its requests, its sources, its guidelines, and the time and money a correct story costs. We have described a method that provides it. The instances are requests editors made, replayed as the product sent them. Each request defines its own correct answer, which a fixed inventory of rules in six areas turns into checks. A program decides what can be counted or parsed, a judge answers narrow questions and cites its evidence, and a person confirms every error before it counts. Accuracy is the share of stories with no confirmed error, reported with its uncertainty, the time to the first words and to the full story, and the cost at list prices. Transcription is scored against hand-corrected references with two error rates that separate wrong words from reordered ones.

The snapshot of December 2026 illustrates what such a measurement shows. The most accurate setup still had a confirmed error in about one story in four, unsupported details were the most common error for every setup, and the cheapest and fastest setups were not the most accurate. Those figures will change with the next model release. The method is what stays, and its present limits are stated: a small sample, one run per request, and a judge whose missed errors are not measured. More requests, repeated runs and a second judge from another maker are the next steps, in that order.

% References, in alphabetical order. They are written by hand, so no BibTeX run is needed.

\clearpage
\onecolumn
\raggedbottom
\appendix
\section{A Worked Example}
\label{app:example}

This appendix follows one story through the checks. The request and the story were constructed for illustration; they are not customer material.

\head{The request.} An editor asks for a short news story on the opening of a bridge. The sources are one news article (\texttt{a1}, published on 13 November 2026) and a search summary. The skeleton asks for an overline, a headline, a short introduction of two to three sentences, three to five sections each with a heading and two to four paragraphs, and a closing paragraph. The guidelines ask for small numbers in words, for the word ``percent'' instead of the sign, and for one or two links to pages named in the sources. The request was made on 15 November 2026.

\head{Stage 1: code.} The program parses the story into blocks and reads them as the parts of the skeleton (\rref{fig:structure}). It finds two sections where three to five were asked, which is a note, and no closing paragraph, which is a violation in Structure. It measures the introduction at four sentences against a range of two to three; one full stop follows an abbreviation, but the introduction is too long whichever way that full stop is read, so the program decides alone: a violation in Length. It finds one link, to the address in the metadata of \texttt{a1}, and passes its text to the judge. It finds one small number in digits, ``3 lanes'', and passes its sentence to the judge. It finds no percent sign.

\head{Stage 2: the judge.} The judge decides that ``3 lanes'' counts things and should be in words: a violation in Style. It decides that the link text describes the page it leads to: no violation in Links. It lists 23 claims in the story and finds labelled units that state 22 of them; the claim that the bridge took three years to build has none (\rref{fig:facts}): a violation in Facts. It finds one statement in quotation marks, attributed to the mayor, and classifies it as \emph{indirect}, because the article \texttt{a1} only reports what the mayor said: a violation in Quotes.

\head{Stage 3: review.} The reviewer opens each of the five violations with its evidence. Four are confirmed. The fifth is dismissed: the reviewer finds that the search summary does give the mayor's words in quotation marks, in a line the judge did not cite, so the statement is direct speech and the flag was a false alarm.

\head{Outcome.} \rref{tab:example} gives the result. The story has confirmed violations in four areas, so $e_A = 0$ for Facts, Structure, Length and Style, and the story does not count towards overall accuracy. It does count as correct in Quotes and in Links. The note on the number of sections changes nothing.

\begin{table}[H]
  \centering
  \caption{The outcome of the worked example, by area.}
  \label{tab:example}
  \footnotesize
  \begin{tabular}{@{}llllc@{}}
    \toprule
    \textbf{Area} & \textbf{Finding} & \textbf{Found by} & \textbf{Review} & $e_A$ \\
    \midrule
    Facts & ``three years of construction'' is stated by no unit & judge & confirmed & 0 \\
    Quotes & the mayor's statement classified as indirect & judge & false alarm & 1 \\
    Links & link text matches its page & code, judge & no flag & 1 \\
    Structure & closing paragraph missing; two sections of three to five (note) & code & confirmed & 0 \\
    Length & introduction of four sentences, two to three asked & code & confirmed & 0 \\
    Style & ``3 lanes'' in digits & code, judge & confirmed & 0 \\
    \bottomrule
  \end{tabular}
\end{table}

\clearpage
\section{The Judge's Tasks}
\label{app:schemas}

Every answer of the judge follows a fixed schema. \rref{lst:labelled} shows the form in which the source material reaches the judge, and \rref{lst:schemas} the answer formats of its main tasks. In every format the reason comes before the verdict.

\begin{lstlisting}[caption={Labelled source material, as the judge receives it (constructed content). Units of the web search summary are labelled \texttt{grounded}; the editor's intent, the other facts and today's date are labelled like the sources.},label={lst:labelled}]
<sources>
<source id="a1" type="web">
<metadata>
[a1#title] title: New bridge opens to traffic
[a1#url] url: https://example.org/news/bridge-opens
[a1#datum] published_date: 2026-11-13
</metadata>
<content>
[a1#1] The city's new bridge was completed this week.
[a1#2] The bridge opened to traffic today.
[a1#3] The mayor said the crossing would shorten the journey to the centre.
[a1#4] It is 420 metres long.
...
</content>
</source>
<source id="grounded" type="grounded_search">
<content>
[grounded#1] "This bridge will shorten the journey to the centre by a quarter of an hour," the mayor said.
...
</content>
</source>
</sources>
[author_intent#1] Short piece on the opening, mention the length of the bridge.
[today] Today is 2026-11-15.
\end{lstlisting}

\begin{lstlisting}[caption={Answer formats of the judge's main tasks. Field order is the order in which the judge fills them.},label={lst:schemas}]
# Listing the claims of a story
claims:
  - excerpt: string      # shortest span of the story that expresses the claim, copied exactly
    claim: string        # the claim as one standalone sentence, every reference resolved

# Finding support for the claims
verdicts:
  - claim_id: string     # C1, C2, ...
    reason: string       # where the material states the claim, or which detail it does not state
    evidence: [label]    # every unit that states the claim or part of it; empty = not supported

# Classifying statements given as direct speech
verdicts:
  - statement_id: string # S1, S2, ...
    reason: string
    form: direct | indirect | altered | not_found
    evidence: [label]    # the units that have the words; empty for not_found

# One link against its page
reason: string           # what the page is about when it does not match the link text
matches: boolean

# One sentence against one style rule
numbers: [string]        # the candidates that break the rule, copied as written; empty = none
\end{lstlisting}

\clearpage
\section{Settings of the Evaluation}
\label{app:settings}

\rref{tab:settings} collects the settings on which the reported figures depend.

\begin{table}[H]
  \centering
  \caption{Settings of the December 2026 release.}
  \label{tab:settings}
  \footnotesize
  \begin{tabular}{@{}P{5.2cm}P{10.6cm}@{}}
    \toprule
    \textbf{Setting} & \textbf{Value} \\
    \midrule
    Requests in the writing test & \nrequests{} (\nlinkrequests{} of them ask for links) \\
    Stories per setup and request & 1 \\
    Request & the captured request, sent unchanged \\
    Call & the product's call for each maker, streamed, with the product's answer limit; OpenRouter for the four setups the product does not use \\
    Retries & up to three, for rate limits, server errors and dropped connections \\
    Judge, narrow questions and listing & Claude Haiku 5.5 \\
    Judge, support for claims and forms of statements & Claude Sonnet 5.5 \\
    Repeated questions for omitted items & groups of at most 15, up to three rounds \\
    Review & every flagged violation, by a person \\
    Times & medians over requests of the time to the first words and to the full story \\
    Cost & mean over requests, from token counts and dated list prices; thinking billed as output \\
    Interval & 95\% Wilson score interval \\
    Transcription recordings & two of three minutes each, ParlaSpeech, Croatian \\
    Transcription measures & word error rate overall and per speaker (cpWER) \\
    \bottomrule
  \end{tabular}
\end{table}

\section{Notation}
\label{app:notation}

\begin{table}[H]
  \centering
  \caption{Notation used throughout.}
  \label{tab:notation}
  \footnotesize
  \renewcommand{\arraystretch}{1.2}
  \begin{tabular}{@{}ll@{}}
    \toprule
    \textbf{Symbol} & \textbf{Meaning} \\
    \midrule
    $r$, $R$ & a request; the set of requests \\
    $\iota, S, F, K, G$ & intent, sources, context, structure and guidelines of a request \\
    $m$, $y_{m,r}$ & a setup (model and reasoning effort); the story it wrote for request $r$ \\
    $\rho$, $a_\rho(r)$ & a rule; whether request $r$ asks for it \\
    $A$, $a_A(r)$ & an area (a set of rules); whether request $r$ asks for any of its rules \\
    $e_A(m,r)$ & 1 if $y_{m,r}$ has no confirmed violation in area $A$, else 0 \\
    $\mathrm{Acc}_A(m)$, $\mathrm{Acc}(m)$ & accuracy in area $A$; overall accuracy \\
    $U(r)$, $C(y)$, $E_c$ & labelled units of a request; claims of a story; units that state claim $c$ \\
    $l_e, h_e, n_e(y)$ & specified range and measured length of part $e$ \\
    $t^{\mathrm{first}}, t^{\mathrm{full}}$ & time to the first words; time to the full story \\
    $n_u(m,r)$, $p_{m,u}$, $c(m,r)$ & tokens of kind $u$; their list price; cost of a story \\
    $S, D, I, N$ & substituted, deleted and inserted words; words in the reference \\
    $R_k, H_j, \pi$ & words of reference speaker $k$; of the model's label $j$; an assignment of labels to speakers \\
    $w_a, w_s, w_c$ & the reader's weights for accuracy, speed and cost \\
    \bottomrule
  \end{tabular}
\end{table}

\end{document}